\documentclass[11pt]{article}
\usepackage[preprint]{acl}

\usepackage{times}
\usepackage{latexsym}

\usepackage[T1]{fontenc}
\usepackage{amsmath}
\usepackage[utf8]{inputenc}
 \usepackage{multirow}
\usepackage{microtype}

\usepackage{inconsolata}

\usepackage{graphicx}
\usepackage{booktabs}
\usepackage{subcaption}

\usepackage{amssymb}
\usepackage{mathtools}
\usepackage{placeins}

\newcommand{\ms}[2]{#1{\scriptsize\, (#2)}}
\newcommand{\bms}[2]{\textbf{#1}{\scriptsize\, (#2)}}

\usepackage{listings,needspace,upquote}
\definecolor{stemInk}{HTML}{20394E}
\definecolor{stemLine}{HTML}{8199AC}
\definecolor{stemBar}{HTML}{E9F1F6}
\definecolor{stemText}{HTML}{202A32}
\newcommand{\STEMpromptfont}{\fontsize{8}{8.35}\selectfont}
\newsavebox{\STEMpromptbox}
\newcommand{\STEMstart}[1]{%
  \par\addvspace{1.5pt}\noindent
  \setlength{\fboxsep}{0pt}\setlength{\fboxrule}{.6pt}%
  \setbox\STEMpromptbox=\hbox\bgroup%
  \minipage{\dimexpr\linewidth-2\fboxrule\relax}%
  \noindent\colorbox{stemBar}{\parbox{\linewidth}{%
    \vspace{1pt}\hspace*{5pt}%
    {\sffamily\bfseries\fontsize{8.2}{8.8}\selectfont\color{stemInk}\strut #1\par}%
    \vspace{1pt}}}\par\nointerlineskip
  {\color{stemLine}\hrule height .3pt}\vspace{1pt}%
  \lstset{basicstyle=\color{stemText}\ttfamily\STEMpromptfont,
    xleftmargin=5pt,xrightmargin=5pt,
    columns=fullflexible,emptylines=0,keepspaces=true,showstringspaces=false,
    breaklines=true,breakatwhitespace=false,breakindent=0pt,
    aboveskip=0pt,belowskip=0pt,numbers=none,language={},upquote=true}%
}
\newcommand{\STEMend}{%
  \par\vspace{1pt}\endminipage\egroup%
  \fcolorbox{stemLine}{white}{\usebox{\STEMpromptbox}}\par\addvspace{1.5pt}%
}
\lstnewenvironment{STEMprompt}[1]{\STEMstart{#1}}{\STEMend}
\newcommand{\STEMnote}[1]{\par\noindent{\small #1\par}}

\title{STEM: Spatio-Temporal Episodic Memory for Long-Horizon Reasoning from Sparse Visual Observations}

\author{%
  \makebox[0.30\textwidth]{Han Wu\textsuperscript{1}}%
  \makebox[0.30\textwidth]{Hongyu Chen\textsuperscript{1}}%
  \makebox[0.30\textwidth]{Hongyan Zhang\textsuperscript{1*}}\\[2pt]
  {\normalfont\textsuperscript{1} School of Computer Science, China University of Geosciences, Wuhan, China}\\[2pt]
  {\normalfont\small
    \makebox[0.30\textwidth]{wupachannie666@gmail.com}%
    \makebox[0.30\textwidth]{chenhongyu@cug.edu.cn}%
    \makebox[0.30\textwidth]{zhanghongyan@cug.edu.cn}%
  }\\[2pt]
  {\normalfont\small * Corresponding author.}%
}
\hypersetup{pdfauthor={Han Wu, Hongyu Chen, Hongyan Zhang}}

\begin{document}
\setlength{\textfloatsep}{9pt plus 2pt minus 2pt}
\setlength{\dbltextfloatsep}{9pt plus 2pt minus 2pt}
\setlength{\floatsep}{7pt plus 2pt minus 2pt}
\setlength{\dblfloatsep}{7pt plus 2pt minus 2pt}
\setlength{\intextsep}{8pt plus 2pt minus 2pt}
\setcounter{dbltopnumber}{3}
\renewcommand{\dbltopfraction}{.86}
\captionsetup{skip=4pt}
\maketitle
\begin{abstract}
Existing multimodal memory frameworks often retrieve relevant frames yet still misidentify the target referent, misread endpoint states, or misjudge the temporal predicate when generating or verifying natural-language claims over sparse longitudinal observations---where acquisition shifts, shifted spatial references, and unobserved intervals constrain what a statement can entail. We introduce \textbf{HASTE}, a cross-domain benchmark that disentangles historical retrieval from linguistic and evidential comprehension across multi-domain trajectory reporting, claim-level verification, and minimal-pair contrasts over paraphrases, spatial referents, and temporal predicates. We further propose \textbf{STEM}, which checks acquisition and semantic compatibility, grounds each referent at individual visits, and tests temporal predicates against the observed states. Across seven backbones, STEM improves temporal accuracy and key-event coverage on HASTE-Report, outperforms the compared memory baselines on MemEye token F1 and ChronoBench OCM exact interval accuracy, and reduces spatial-reference and temporal-predicate errors. Code is available at \mbox{\url{https://github.com/wuhan66/STEM}}.

\end{abstract}

\section{Introduction}

Real-world entities evolve continuously, whereas visual observations of persistent entities---such as multi-year satellite monitoring of a site or repeated examinations of a patient---are sparse, irregular, and captured under varying acquisition conditions. Because these images provide only incomplete snapshots rather than a continuous record, the challenge lies not merely in interpreting single frames, but in integrating cross-temporal observations into a coherent, accurate longitudinal narrative.

\begin{figure}[t]
\centering
\includegraphics[width=\columnwidth]{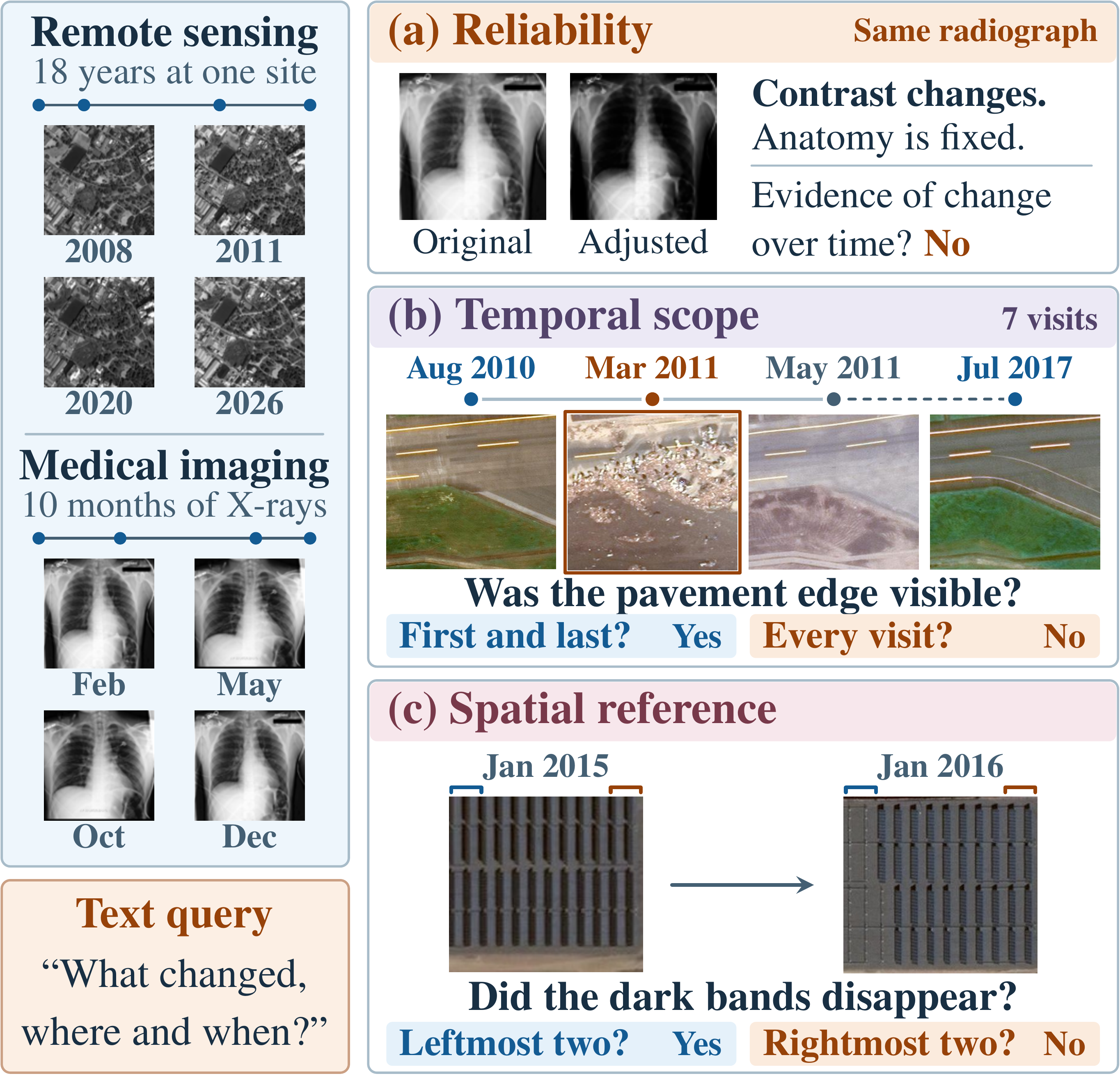}
\caption{\textbf{What can sparse observations establish?}}
\label{fig:motivation}
\end{figure}

As illustrated in Figure~\ref{fig:motivation}, (a) varying acquisition conditions can alter appearance without changing the underlying entity; (b) a pavement edge visible at the first and last visits but obscured in between shows that changing only the temporal scope alters the historical evidence required; and (c) shifting the spatial reference can reverse a change conclusion even when the images and dates remain fixed. Consequently, recognizing every frame accurately does not guarantee valid longitudinal statements. \textbf{Models can still mistake acquisition differences for genuine change, overgeneralize local observations across an interval, or attribute changes to the wrong spatial entity.}

Recent benchmarks study longitudinal reasoning in satellite imagery~\citep{li2026geochrono} and successive chest radiographs~\citep{cho2026micxr}. Multimodal research has further explored spatiotemporal grounding~\citep{lei-etal-2020-tvqa,wang2024lstp}, multi-image instruction tuning~\citep{jiang2024mantis,li2024llavanext}, and long-video understanding~\citep{ren2025vamba,wang2025lvbench}, while RAG~\citep{lewis2020rag} and multimodal memory~\citep{lin2025hippomm,yeo2025worldmm} provide access to earlier observations. Despite these advances in longitudinal reasoning, grounding, and memory retrieval, selecting and verifying historical evidence according to the semantic requirements of a natural-language claim remains underexplored. 

Even when a model retrieves or cites the right frames, existing capabilities do not guarantee that it correctly interprets the target, its observed states, or their relations. Bridging this gap requires a fine-grained link between linguistic change claims and cross-temporal visual evidence: \textbf{models must determine which observations are necessary from the target reference, spatial relation, comparison attribute, and temporal semantics, and jointly verify entity correspondence, attribute comparability under varying acquisition conditions, and temporal support rather than merely accessing historical information.} Our contributions are threefold:

\noindent\textbf{Benchmark.} We introduce \textbf{HASTE} (Historical Abductive Spatio-Temporal Evolution), a three-tier benchmark linking longitudinal reporting on 3,000 trajectories and 41,689 images from fMoW, MIMIC-CXR, and ADNI~\citep{christie2018fmow,johnson2019mimic,petersen2010adni} to claim audits and minimal pairs varying phrasing, spatial reference, or temporal predicates.

\noindent\textbf{Framework.} We propose \textbf{STEM} (Spatio-Temporal Episodic Memory), a multimodal memory framework that grounds the queried referent at each visit and checks whether its observed states support the requested temporal relation. Memory maintenance preserves the original observations when interpretations change.

\noindent\textbf{Empirical Analysis.} Across seven backbones, STEM improves temporal accuracy and key-event coverage on HASTE-Report. It also outperforms the compared memory baselines on MemEye token F1 and ChronoBench OCM exact interval accuracy. Fixed-citation audits and linguistic contrasts further separate retrieval gaps from post-retrieval errors in referent grounding, state reading, and temporal-predicate verification, which STEM's decomposed reasoning mitigates.

\section{Related Work}

\noindent\textbf{Longitudinal reasoning and grounding.}
Retrieval-based methods locate relevant temporal segments in long videos~\citep{ren2025videorag,yuan2025videoexplorer,liu-etal-2026-trace-temporal} and image sequences~\citep{ding2026longearthseek}. V-RAG~\citep{chen2025document} retrieves and filters visual evidence by query relevance before generating an answer. In satellite monitoring and longitudinal medical imaging~\citep{lachinov2023medical}, however, sparse visits and shifting acquisition conditions impose strict semantic constraints on natural-language claims: a feature absent in Jan. and first observed in May supports only a bounded appearance interval rather than an exact date, and verifying disappearance requires grounding the same spatial referent even after the feature is gone.

\noindent\textbf{Memory for visual histories.}
To bridge such sparse, cross-temporal dependencies, agentic systems increasingly rely on external memory to manage long contexts~\citep{zhong2024memorybank,packer2023memgpt}, link related records~\citep{edge2024graphrag,gutierrez2024hipporag,xu2025amem}, and support visual recall~\citep{guo2026memeye,tang2026dmv}. Recent work further explores provenance tracking~\citep{tang2026mhgmem} and belief revision~\citep{meng2026beliefmem}. How to use acquisition conditions to decide which visits support a claim and when to revise an earlier interpretation remains less explored.

\noindent\textbf{Evidential attribution and behavioral probing.}
Determining whether such memory frameworks genuinely ground linguistic claims---rather than merely retrieving plausible frames---further requires disentangling retrieval from comprehension. In NLP, ALCE decouples citation attribution from answer correctness~\citep{gao-etal-2023-enabling}, while CheckList and contrast sets probe local decision boundaries via controlled linguistic edits~\citep{ribeiro-etal-2020-beyond,gardner-etal-2020-evaluating}. This leaves an open question: how can we tell whether a claimed change is supported by the cited historical images?

\section{Methodology}

\begin{figure}[t]
\centering
\includegraphics[width=\columnwidth]{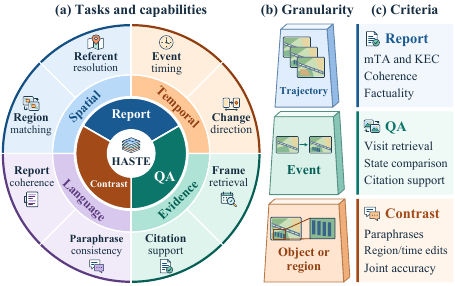}
\caption{\textbf{HASTE tasks.}}
\label{fig:haste_tasks}
\end{figure}

\subsection{HASTE Benchmark}
\label{sec:haste_benchmark}

As shown in Figure~\ref{fig:haste_tasks}, we organize \textbf{HASTE} into three complementary tiers: \textbf{HASTE-Report} (3,000 trajectories, 41,689 images) evaluates trajectory-level longitudinal reporting; \textbf{HASTE-QA} (500 sites, 571 questions) evaluates historical evidence retrieval and claim verification; and \textbf{HASTE-Contrast} (420 questions, 840 pairs) probes semantic sensitivity under controlled linguistic edits.

\noindent\textbf{HASTE-Report} evaluates long-horizon narrative synthesis over sparse, irregular observations of persistent entities across three domains: fMoW (2,000 sites, 27,484 images)~\citep{christie2018fmow}, MIMIC-CXR (500 patients, 7,362 images)~\citep{johnson2019mimic}, and ADNI (500 subjects, 6,843 images)~\citep{petersen2010adni}, split strictly by site or subject. Each observation includes an image, timestamp, visual description, and available acquisition metadata. Starting from the current frame, models may iteratively request earlier visits (or ingest history directly) to summarize key state changes and their evidence-supported time bounds while distinguishing genuine evolution from acquisition shifts. Reports are constructed via single-frame description, cross-visit event extraction, chronological synthesis, and manual auditing. Annotators revised $3.00\%$ of frame descriptions, $11.30\%$ of events, and $13.70\%$ of reports, retaining $91.70\%$.

\noindent\textbf{HASTE-QA} reorganizes 500 trajectories, spanning \emph{Object}, \emph{Event}, and \emph{Trajectory} granularities alongside hard temporal cases (transient features, intermediate stages, and acquisition interference). To verify whether retrieved frames genuinely support generated claims, we curate a gold-annotated diagnostic subset of 31 development sites covering 35 change events with explicit targets, stable landmarks, attributes, endpoint states, reference frames, and temporal brackets. Pairing each event with a broad site-history request and a targeted question under identical cutoffs yields 66 unique questions and 70 question--event records. Under a fixed budget (up to 4 frames), we track five diagnostic measures---\emph{Both opened}, \emph{Compared}, \emph{Admitted}, \emph{Both correct}, and \emph{Supported}---and add a fixed-citation control that holds all citation sequences constant while varying only local state reading.

\noindent\textbf{HASTE-Contrast} pairs each changing target region with an adjacent unchanged control region. Systematically crossing 2 spatial referents, 3 endpoint temporal predicates (\emph{appear}, \emph{disappear}, and \emph{endpoint equality}: visibly present at both endpoints or absent at both), and 2 paraphrases yields 420 binary questions, regrouped into 840 minimal pairs: 210 paraphrase, 210 spatial, and 420 temporal. Each contrast set $\mathcal{P}$ is scored by joint accuracy:

\begin{flalign}
&\scalebox{0.91}{$\displaystyle
\operatorname{JointAcc}
=
\frac{1}{|\mathcal{P}|}
\sum_{(i,j)\in\mathcal{P}}
\mathbb{1}[\hat{y}_i = y_i]\,\mathbb{1}[\hat{y}_j = y_j].
$} && \label{eq:joint_acc}
\end{flalign}
Appendix~\ref{app:haste_metrics} defines the fixed-evidence and retrieval-conditioned scores. All event-level records and all contrast questions are gold annotations finalized via independent review and adjudication.

\begin{figure*}[t]
\centering
\includegraphics[width=\textwidth]{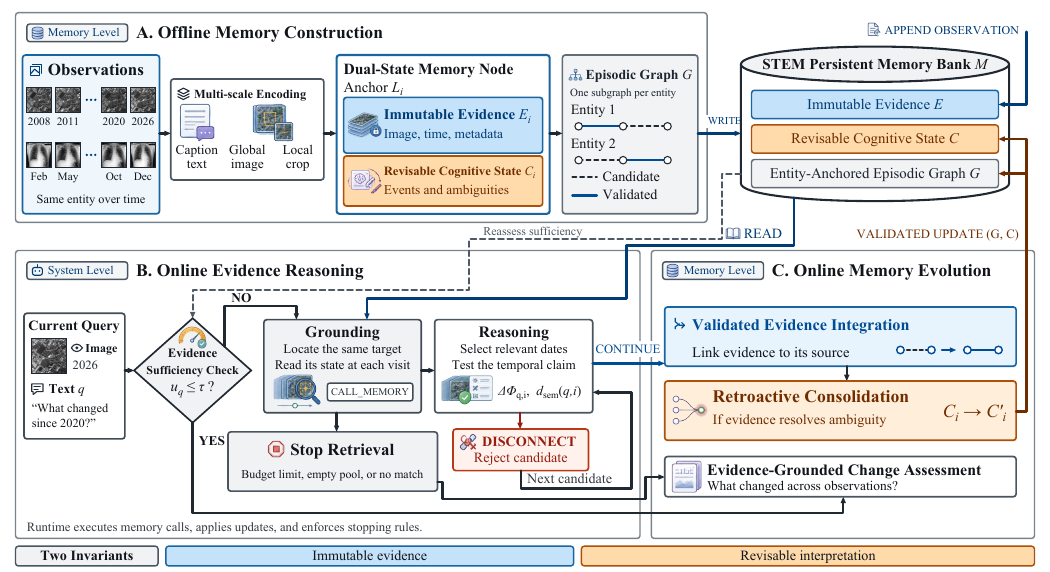}
\caption{\textbf{STEM.} Memory stores visits to each entity (A). Grounding identifies the target and its state at each visit. Reasoning checks whether the selected dates support the claim (B). Accepted comparisons can revise an interpretation while preserving its sources (C).}
\label{fig:stem_overview}
\end{figure*}

\subsection{Evidence-Governed Memory Lifecycle}
\label{sec:memory_lifecycle}

To determine whether sparse historical observations support a longitudinal claim, STEM retrieves earlier visits and checks whether they provide comparable evidence. For claim-level queries, it also tests the requested temporal predicate against independently read states of the same target. Figure~\ref{fig:stem_overview} shows the three stages: entity-centric memory construction, evidence-conditioned access and verification, and evidence-grounded memory evolution. At query time \(t_q\), STEM receives a current observation \(O_q\), a request \(q\), and an entity-specific historical memory \(\mathcal M\). Each observation is stored as a dual-state memory node \(\mathcal M_i=\langle E_i,C_i\rangle\), where \(E_i\) preserves the immutable observational record and base representations, and \(C_i\) maintains the system's revisable interpretation. During inference, STEM distinguishes retrieved candidates \(\mathcal R_q\), admitted evidence \(\mathcal A_q\), and the active evidence context \(\mathcal H_q\):
\begin{equation}
\mathcal H_q = \{E_q\}\cup\{E_i:i\in\mathcal A_q\}, \quad \mathcal A_q \subseteq \mathcal R_q.
\label{eq:evidence_sets}
\end{equation}
Because \(\mathcal R_q\) only selects candidates for compatibility assessment while \(\mathcal A_q\) retains those accepted for reasoning, retrieval relevance alone does not establish evidence admissibility.

The lifecycle governs whether additional historical evidence is needed, whether retrieved candidates are admissible, and whether admitted evidence justifies revising prior interpretations. Two invariants constrain all updates: the evidence record remains unchanged (\(E_i'=E_i\)), while the cognitive state either retains its previous value or adopts a revised interpretation (\(C_i'\in\{C_i,\widehat C_i\}\)). These invariants ensure that raw records remain immutable while interpretations evolve only when supported by newly admitted evidence.

Crucially, this evidence-governed lifecycle operates at two aligned granularities: \emph{visit-level} nodes support trajectory-wide narrative synthesis in HASTE-Report, whereas \emph{region-pair-level} grounding and predicate verification support fine-grained claim adjudication in HASTE-QA and HASTE-Contrast.

\subsection{Entity-Centric Memory Construction}
\label{sec:memory_construction}

We build persistent entity-centric memory by combining scale-decoupled encoding, dual-state separation, and entity-anchored episodic organization.

\noindent\textbf{Scale-decoupled evidence encoding.}
Given an observation \(O_i=(I_i,L_i,t_i,\Phi_i)\), STEM extracts three complementary embeddings from its textual and visual content: a caption embedding \(E_i^{(\mathrm{txt})}\) from a text encoder, a scene-level embedding \(E_i^{(\mathrm{glo})}\) from a global visual encoder, and a target-region embedding \(E_i^{(\mathrm{loc})}\) from a local visual encoder. Decoupling global and local visual representations preserves multi-granularity details rather than collapsing the observation into a single vector.

\noindent\textbf{Dual-state memory representation.}
To separate raw observations from evolving interpretations, each memory node \(\mathcal M_i=\langle E_i,C_i\rangle\) pairs an immutable evidence state \(E_i\) with a revisable cognitive state \(C_i\). The evidence state preserves the original observation and its base representations:
\begin{equation}
\scalebox{0.9}{$
E_i=\langle I_i,L_i,t_i,\Phi_i,T_i^{(\mathrm{cap})},E_i^{(\mathrm{txt})},E_i^{(\mathrm{glo})},E_i^{(\mathrm{loc})}\rangle
$}
\label{eq:evidence_record}
\end{equation}
where \(I_i\) is the source image, \(L_i\) is the persistent entity anchor, \(t_i\) is the acquisition timestamp, \(\Phi_i\) contains the acquisition metadata, and \(T_i^{(\mathrm{cap})}\) is the observation caption. In contrast, the cognitive state maintains the system's current interpretation:
\begin{equation}
C_i=\left\langle S_i,\mathcal V_i,\mathcal U_i,\gamma_i\right\rangle,
\label{eq:cognitive_state}
\end{equation}
where \(S_i\) denotes the interpreted state summary, \(\mathcal V_i\) contains supported events, \(\mathcal U_i\) records unresolved historical ambiguities, and \(\gamma_i\) represents confidence. In implementation, these fields are structured as cognitive phase, abductive action, transition chain, and confidence.

\noindent\textbf{Entity-anchored episodic organization.}
STEM organizes memory nodes into entity-specific episodic subgraphs:
\begin{equation}
\mathcal G=\bigcup_{L\in\mathcal L}\mathcal G_L,
\quad
\mathcal G_L=\left(\mathcal N_L,\mathcal D_L^{\mathrm{cand}},\mathcal D_L^{\mathrm{val}}\right)
\label{eq:entity_graph}
\end{equation}
where \(\mathcal L\) is the set of persistent entity anchors, \(\mathcal N_L\) contains observations associated with entity \(L\), each stored once under its anchor \(L_i\), and \(\mathcal D_L^{\mathrm{cand}}\) and \(\mathcal D_L^{\mathrm{val}}\) denote candidate and validated temporal edges, respectively. For a query on entity \(L_q\) at time \(t_q\), candidate edges are restricted to earlier observations of the same entity, satisfying \(L_i=L_q\) and \(t_i<t_q\), i.e., \((i,q)\in\mathcal D_{L_q}^{\mathrm{cand}}\). A candidate edge represents a potential comparison rather than a causal relation and becomes a validated continuation edge only after compatibility verification (Section~\ref{sec:evidence_access}).

\subsection{Evidence-Conditioned Access and Verification}
\label{sec:evidence_access}

At query time, STEM iteratively assesses evidence sufficiency, retrieves entity- and time-constrained candidates when needed, and verifies candidate compatibility before admission. Each \(F_{\bullet}\) denotes a runtime operation. The implementation uses model calls and applies rule-based checks where applicable (Appendix~\ref{app:stem-prompts}).

\noindent\textbf{Evidence-sufficiency-guided access.}
Let \(\mathcal H_q^{(r)}\) denote the active evidence context at retrieval round \(r\), initialized with the current observation and expanded with admitted historical evidence:
\begin{equation}
\scalebox{0.85}{$\displaystyle
\mathcal H_q^{(0)}=\{E_q\},
\mathcal H_q^{(r+1)}
=\mathcal H_q^{(r)}
\cup\left\{E_i:i\in\mathcal A_q^{(r)}\right\}.
$}
\label{eq:evidence_context}
\end{equation}
Conditioned on the request \(q\) and \(\mathcal H_q^{(r)}\), the backbone computes an operational evidence-insufficiency score
\begin{equation}
u_q^{(r)}=F_{\mathrm{suff}}\left(q,\mathcal H_q^{(r)}\right)\in[0,1].
\label{eq:sufficiency_score}
\end{equation}
When \(u_q^{(r)}>\tau\), STEM triggers historical access by issuing a memory request \(\left(t_r^{(r)},\mathcal I_q^{(r)}\right)\) specifying the target interval \(t_r^{(r)}\) and retrieval intent \(\mathcal I_q^{(r)}\).

\noindent\textbf{Entity-temporal constrained retrieval.}
Given a requested interval \(t_r\), STEM constructs the eligible candidate pool under entity and temporal constraints:
\begin{equation}
  \scalebox{0.9}{$\displaystyle
  \mathcal P_q(t_r)=
  \left\{i\in\mathcal N:
  L_i=L_q,\; t_i<t_q,\; t_i\in t_r\right\},
  $}
  \label{eq:candidate_pool}
  \end{equation}
  where \(\mathcal N=\bigcup_{L\in\mathcal L}\mathcal N_L\) is the set of all stored nodes. Candidates in \(\mathcal P_q(t_r)\) are ranked by weighted cosine similarity across textual, global-visual, and local-visual embeddings, indexed by \(m\in\{\mathrm{txt},\mathrm{glo},\mathrm{loc}\}\):
  \begin{equation}
  \begin{aligned}
  S(q,i) &= \alpha s_{\mathrm{txt}} + \beta_1 s_{\mathrm{glo}} + \beta_2 s_{\mathrm{loc}},\\
  s_m &= \operatorname{Sim}\!\left(E_q^{(m)},E_i^{(m)}\right),
  \end{aligned}
  \label{eq:multi_scale_retrieval}
  \end{equation}
  yielding the top-\(k\) provisional candidate set \(\mathcal R_q = \operatorname{TopK}_{i\in\mathcal P_q(t_r)} S(q,i)\) for compatibility verification. In our implementation, we set retrieval weights $(\alpha, \beta_1, \beta_2) = (0.40, 0.20, 0.40)$ and consider up to $k=5$ provisional candidates per round.

\noindent\textbf{Acquisition-condition-aware evidence admission.}
A semantically relevant candidate may still confound visual comparison due to differences in acquisition geometry, spatial resolution, illumination, or imaging protocols. STEM therefore decouples retrieval from admission by evaluating both metadata discrepancy \(\Delta\Phi_{q,i}=d_{\Phi}(\Phi_q,\Phi_i)\) and semantic discrepancy \(d_{\mathrm{sem}}(q,i)=\frac{1}{2}\big(1-\operatorname{Sim}(E_q^{(\mathrm{txt})},E_i^{(\mathrm{txt})})\big)\), where \(d_{\Phi}\) aggregates normalized differences over continuous acquisition fields and mismatch indicators over categorical fields while ignoring unavailable fields.

Based on the two memory nodes, discrepancy signals, and retrieval intent, a fixed-schema gate assigns each candidate a binary admission decision \(g_{q,i}\in\{\mathrm{CONTINUE},\mathrm{DISCONNECT}\}\):
\begin{equation}
\scalebox{0.9}{$\displaystyle
g_{q,i}=F_{\mathrm{gate}}\left(\mathcal M_q,\mathcal M_i,\Delta\Phi_{q,i},d_{\mathrm{sem}}(q,i),\mathcal I_q\right).
$}
\label{eq:compatibility_function}
\end{equation}
Candidates with \(g_{q,i}=\mathrm{CONTINUE}\) form the admitted set \(\mathcal A_q^{(r)}=\{i\in\mathcal R_q:g_{q,i}=\mathrm{CONTINUE}\}\), entering \(\mathcal H_q^{(r+1)}\) and establishing validated continuation edges, whereas \(\mathrm{DISCONNECT}\) filters out candidate \(i\) without halting evaluation of the remaining candidates.

In the satellite pipeline, a candidate is admitted only if it passes visual correspondence, endpoint visibility, and continuation checks with confidence at least $0.80 + 0.15 \times \mathrm{risk}$, where $\mathrm{risk} = \mathrm{clip}(\max(\Delta\Phi_{\mathrm{norm}}, f_{\mathrm{cloud}}, 0.5 f_{\mathrm{missing}}), 0, 1)$ aggregates normalized metadata discrepancies, cloud fraction, and missing-field fraction. In clinical domains, admission enforces discrete protocol compatibility (matching projection view for radiographs; matching field strength and sequence type for MRI) alongside the semantic continuation gate.

\noindent\textbf{Query-driven referent grounding and temporal-predicate reasoning.}
When verifying claim-level queries (HASTE-QA/Contrast), STEM instantiates evidence verification by decoupling linguistic query parsing, isolated regional grounding, and temporal-predicate adjudication (prompt templates in Appendix~\ref{app:stem-prompts}).
First, \emph{query decomposition} parses the natural-language request \(q\) into structured fields---target region, stationary landmarks, spatial relation, visual property, and temporal constraint---replacing raw-query matching.
For \emph{regional grounding}, STEM applies \emph{joint localization} with explicit \emph{spatial constraints} (e.g., separating opposing sides of a shared landmark) and performs \emph{cross-visit alignment} to bind the same physical footprint across candidate dates even when the target object is absent.
Grounding describes the state of that footprint in each dated view independently, with the temporal predicate withheld.
Reasoning uses the localized views, an \emph{adaptive visual prompt}, and the per-visit descriptions to test the requested temporal predicate. The \emph{equality rule} requires visible presence at both endpoints or visible absence at both and leaves the intervening interval unresolved. For satellite queries, \emph{segment priority} ranks adjacent candidate boundaries using visual and textual change, episode relevance, and the original retrieval rank. Online comparison also prioritizes unresolved endpoints and feasible interval refinement (Appendix~\ref{app:segment_priority}).

\begin{table}[!b]
\centering
\scriptsize
\captionsetup{skip=3pt}
\setlength{\tabcolsep}{1.7pt}
\renewcommand{\arraystretch}{1.01}
\resizebox{\columnwidth}{!}{%
\begin{tabular}{@{}lccccc@{}}
\toprule
\textbf{Method} &
\textbf{mTA}$\uparrow$ &
\textbf{mSA}$\uparrow$ &
\textbf{mLC}$\uparrow$ &
\textbf{KEC}$\uparrow$ &
\textbf{STHR}$\downarrow$ \\
\midrule

\textbf{InternVL2 8B} & 27.26 & 19.08 & 2.28 & 10.64 & 63.74 \\
+\enspace Sliding~\citep{xiao2023streaming} & 24.53 & 20.50 & 2.02 & 16.08 & 80.81 \\
+\enspace V-RAG~\citep{chen2025document} & 25.02 & 20.96 & 2.42 & 14.86 & 71.13 \\
+\enspace GraphRAG~\citep{edge2024graphrag} & 39.76 & 28.62 & 2.60 & 25.51 & 58.30 \\
+\enspace HippoRAG~\citep{gutierrez2024hipporag} & 39.43 & 29.67 & 3.04 & 25.16 & 59.89 \\
+\enspace A-MEM~\citep{xu2025amem} & 41.77 & 32.85 & 3.04 & 31.68 & 55.28 \\
\textbf{+\enspace STEM} & \textbf{45.87} & \textbf{38.73} & \textbf{3.10} & \textbf{41.20} & \textbf{49.53} \\

\midrule
\textbf{Qwen2-VL 7B} & 28.27 & 17.47 & 1.82 & 7.11 & 78.81 \\
+\enspace Sliding~\citep{xiao2023streaming} & 31.90 & 24.41 & 2.19 & 19.07 & 67.25 \\
+\enspace V-RAG~\citep{chen2025document} & 28.58 & 22.22 & 2.53 & 15.39 & 56.62 \\
+\enspace GraphRAG~\citep{edge2024graphrag} & 40.43 & 24.58 & \textbf{3.06} & 23.96 & 58.00 \\
+\enspace HippoRAG~\citep{gutierrez2024hipporag} & 41.09 & 30.44 & 2.60 & 36.55 & 54.24 \\
+\enspace A-MEM~\citep{xu2025amem} & 41.57 & 32.05 & 3.01 & 34.81 & 58.26 \\
\textbf{+\enspace STEM} & \textbf{44.45} & \textbf{36.86} & 3.04 & \textbf{39.25} & \textbf{53.28} \\

\midrule
\textbf{Gemma 4 12B} & 37.10 & 29.84 & 2.71 & 28.40 & 59.10 \\
+\enspace Sliding~\citep{xiao2023streaming} & 39.05 & 31.72 & 2.84 & 31.65 & 54.30 \\
+\enspace V-RAG~\citep{chen2025document} & 38.26 & 30.92 & 2.96 & 30.62 & 49.70 \\
+\enspace GraphRAG~\citep{edge2024graphrag} & 43.12 & 35.26 & 3.18 & 36.48 & 46.80 \\
+\enspace HippoRAG~\citep{gutierrez2024hipporag} & 44.18 & 37.40 & 3.25 & 41.30 & 43.90 \\
+\enspace A-MEM~\citep{xu2025amem} & 43.76 & 38.05 & 3.31 & 39.84 & 45.10 \\
\textbf{+\enspace STEM} & \textbf{47.75} & \textbf{40.68} & \textbf{3.34} & \textbf{44.00} & \textbf{40.80} \\

\midrule
\textbf{Claude Opus 4.8} & 50.65 & 43.90 & 3.63 & 47.20 & 35.80 \\
\textbf{+\enspace STEM} & \textbf{55.05} & \textbf{48.12} & \textbf{3.92} & \textbf{52.40} & \textbf{29.60} \\

\cmidrule(lr){1-6}
\textbf{GPT-5.5} & 51.40 & 44.55 & 3.58 & 48.10 & 35.20 \\
\textbf{+\enspace STEM} & \textbf{55.50} & \textbf{48.85} & \textbf{3.88} & \textbf{52.90} & \textbf{30.00} \\

\bottomrule
\end{tabular}%
}
\caption{HASTE-Report. Each + row uses the backbone above it. Bold marks the best mean over three runs. Table~\ref{tab:main_results_full} reports standard deviations.}
\label{tab:main_results}
\end{table}

\begin{table*}[!t]
\centering
\captionsetup{skip=3pt}
\caption{Main comparison across MemEye~\citep{guo2026memeye} and ChronoBench~\citep{li2026geochrono}.}
\label{tab:main_comparison}
\small
\setlength{\tabcolsep}{2.45pt}
\renewcommand{\arraystretch}{1.05}

\resizebox{\textwidth}{!}{%
\begin{tabular}{@{}lccccc|c|ccc|ccc@{}}
\toprule
& \multicolumn{5}{c|}{MemEye}
& OCM
& \multicolumn{3}{c|}{OHM-RGB}
& \multicolumn{3}{c}{OHM-NIR} \\
\cmidrule(lr){2-6}
\cmidrule(lr){7-7}
\cmidrule(lr){8-10}
\cmidrule(lr){11-13}

Method
& MCQ & F1 & H@3 & nDCG@3 & P@3
& Exact
& Exact & Stage F1 & Stage R
& Exact & Stage F1 & Stage R \\
\midrule
\multicolumn{13}{@{}l}{\textit{Shared-reader memory comparisons}} \\

A-MEM~\citep{xu2025amem}
& 52.36 & 33.23 & 62.80 & 36.55 & 29.38
& 31.66
& 18.64 & 77.22 & 70.97
& 17.95 & 76.88 & 70.39 \\

DualMem~\citep{tang2026dmv}
& 56.20 & 32.74 & 69.81 & 47.61 & 35.40
& 32.98
& 19.55 & 76.90 & 70.40
& 19.09 & 76.43 & 69.56 \\

G-Memory~\citep{zhang2025gmemory}
& 53.57 & 31.45 & 66.31 & 41.69 & 31.54
& 31.26
& 17.50 & 75.81 & 69.30
& 16.82 & 75.18 & 68.25 \\

HippoMM~\citep{lin2025hippomm}
& 47.30 & 27.24 & 55.80 & 34.08 & 26.59
& 35.23
& 20.00 & 76.15 & 69.76
& 18.86 & 75.50 & 68.78 \\

M2A-store~\citep{feng2026m2a}
& 58.09 & 34.54 & 73.32 & 47.85 & 35.85
& 30.20
& 17.50 & 76.81 & 70.76
& 17.50 & 76.41 & 69.96 \\

M3-Agent~\citep{long2025m3agent}
& 57.68 & 32.79 & 67.65 & 44.36 & 32.97
& 31.92
& 19.77 & 76.34 & 69.55
& 19.32 & 75.78 & 68.71 \\

MHG-Mem~\citep{tang2026mhgmem}
& 57.35 & 33.05 & 66.31 & 42.40 & 32.08
& 37.35
& 17.73 & 75.41 & 68.44
& 18.18 & 74.70 & 67.52 \\

MIRIX~\citep{wang2025mirix}
& 53.10 & 32.81 & 61.46 & 39.29 & 29.47
& 29.54
& 18.86 & 76.76 & 70.36
& 18.18 & 76.40 & 69.56 \\

MMA-RAG~\citep{lu2026mma}
& 46.97 & 29.50 & 51.48 & 34.83 & 23.99
& 32.32
& 19.55 & 76.41 & 69.85
& 19.09 & 75.95 & 69.10 \\

V-RAG~\citep{chen2025document}
& 57.01 & 32.48 & 68.73 & 45.11 & 33.69
& 31.66
& 19.55 & 76.38 & 69.77
& 19.09 & 75.90 & 69.05 \\

Omni-SimpleMem~\citep{liu2026omnisimplemem}
& 54.78 & 30.79 & 68.19 & 44.34 & 33.69
& 28.21
& 16.82 & 76.29 & 69.84
& 16.59 & 75.85 & 68.88 \\

WorldMM~\citep{yeo2025worldmm}
  & 58.15 & 32.37 & 69.00 & 45.56 & 34.68
  & 32.72
  & 17.95 & 75.70 & 68.86
  & 17.50 & 74.87 & 67.79 \\

  \textbf{STEM} (OCM anchor5)
  & \textbf{59.84} & \textbf{37.25} & \textbf{79.51}
  & \textbf{50.22} & \textbf{38.72}
  & \textbf{46.89}
  & \textbf{20.23} & \textbf{77.71} & \textbf{71.94}
  & \textbf{20.68} & \textbf{77.34} & \textbf{71.51} \\

  \midrule
  \multicolumn{13}{@{}l}{\textit{Matched dates}} \\
  GeoChrono~\citep{li2026geochrono}
  & \multicolumn{5}{c|}{} & 71.13
  & 32.05 & 82.25 & 75.00
  & 34.77 & 83.80 & 77.62 \\

  \textbf{STEM}
  & \multicolumn{5}{c|}{} & \textbf{73.25}
  & \textbf{32.95} & \textbf{83.57} & \textbf{83.32}
  & \textbf{36.59} & \textbf{84.31} & \textbf{84.01} \\

\bottomrule
\end{tabular}%
}
\par\vspace{3pt}
\end{table*}

\subsection{Evidence-Grounded Memory Evolution}
\label{sec:memory_evolution}

After compatibility verification, STEM integrates admitted observations into the active context and separately evaluates whether new evidence resolves prior historical ambiguities.

\noindent\textbf{Validated evidence integration.}
Admitted candidates \(\mathcal A_q^{(r)}\) are appended to the active evidence context \(\mathcal H_q^{(r+1)}\) via Eq.~\eqref{eq:evidence_context} and linked in the corresponding entity-specific episodic graph:
\begin{equation}
\mathcal D_{L_q}^{\mathrm{val}}
\leftarrow
\mathcal D_{L_q}^{\mathrm{val}}
\cup
\left\{(i,q):i\in\mathcal A_q^{(r)}\right\}.
\label{eq:validated_graph_update}
\end{equation}
Rejected candidates are excluded from \(\mathcal D_{L_q}^{\mathrm{val}}\), while admitted observations retain their original records and provenance.

\noindent\textbf{Memory maintenance.}
The admission gate \(F_{\mathrm{gate}}\) determines whether a candidate enters the current evidence context. Updating a stored interpretation requires a separate acquisition check, \(F_{\mathrm{sanity}}\), to guard against interpreting appearance shifts as state changes:
\begin{equation}
\chi_{q,i}=F_{\mathrm{sanity}}(\Phi_q,\Phi_i)\in\{0,1\},
\label{eq:sanity_check}
\end{equation}
blocking revision of \(C_i\) when \(\chi_{q,i}=0\). When \(\chi_{q,i}=1\) and the historical node contains unresolved ambiguities (\(\mathcal U_i\neq\emptyset\)), the backbone proposes a revised state \(\widehat C_i\) and revision flag \(z_{q,i}\in\{0,1\}\):
\begin{equation}
\begin{aligned}
(\widehat C_i,z_{q,i})={}&
F_{\mathrm{consol}}\bigl(\mathcal M_i,\mathcal M_q,\\
&\quad \Delta\Phi_{q,i},d_{\mathrm{sem}}(q,i),\mathcal I_q\bigr).
\end{aligned}
\label{eq:consolidation_proposal}
\end{equation}

The runtime commits the revision as \(C_i'=\widehat C_i\) only when both checks succeed (\(\chi_{q,i}=1\) and \(z_{q,i}=1\)). Otherwise, the previous cognitive state is retained (\(C_i'=C_i\)), while the evidence record remains immutable (\(E_i'=E_i\)). This retrieval-verification-consolidation loop continues until the evidence is sufficient (\(u_q^{(r)}\le\tau\)), the retrieval budget \(B\) is exhausted, or no further candidate is admitted. STEM then generates the final evolution report \(Y_q\) from \(\mathcal H_q\) and the associated cognitive states.

\section{Experiments}
\label{sec:evaluation_setup}

\begin{table}[!t]
\centering
\footnotesize
\captionsetup{skip=3pt}
\setlength{\tabcolsep}{2pt}
\renewcommand{\arraystretch}{1.01}
\begin{tabular*}{\columnwidth}{@{\extracolsep{\fill}}lrrr@{}}
\toprule
Model variant & Paraphrase & Spatial & Temporal\\
\midrule
\textbf{STEM} & \textbf{46.67} & \textbf{41.43} & \textbf{44.11} \\
\midrule
\multicolumn{4}{@{}l}{\textit{Grounding}}\\
w/o Joint Localization & 45.71 & 38.21 & 42.32 \\
w/o Spatial Constraints & 43.33 & 33.93 & 38.57 \\
w/o Cross-visit Alignment & 42.62 & 35.00 & 40.71 \\
w/o Per-visit Descriptions & 35.71 & 27.50 & 32.68 \\
w/ Fixed Visual Prompt & 43.81 & 36.79 & 38.39 \\
\midrule
\multicolumn{4}{@{}l}{\textit{Reasoning}}\\
w/ Raw Query & 40.00 & 36.79 & 38.04 \\
w/o Segment Priority & 21.67 & 18.21 & 20.36 \\
w/o Equality Rule & 40.48 & 31.07 & 34.46 \\
\bottomrule
\end{tabular*}
\caption{\textbf{Component ablations.} Joint accuracy (\%) requires direct comparison of the reference dates and two correct answers.}
\label{tab:stem_ablation}
\end{table}

\noindent\textbf{Setup.}
HASTE-Report encodes captions with \texttt{all-MiniLM-L6-v2}, global images with CLIP ViT-L/14, and local crops with SigLIP. It uses an access threshold of $\tau=0.85$ and considers up to $k=5$ candidates per round. The external STEM runs and shared-reader comparisons on MemEye and ChronoBench use Qwen3-VL-8B-Instruct. GeoChrono uses its released weights. HASTE-QA, HASTE-Contrast, and the component ablations use Gemma~4~12B~IT. HASTE-Report evaluates visit-level memory across three domains. On satellite imagery, HASTE-QA tests regional grounding and claim support, and HASTE-Contrast probes spatial reference and temporal reasoning with fixed or retrieved evidence.

\subsection{Longitudinal Reporting}
\label{sec:exp_reporting}

We report mTA, mSA, and KEC (0--100), mLC (1--5), and STHR, the percentage of valid reports flagged with the highest hallucination severity by the text-based reference judge. Table~\ref{tab:main_results} reports held-out HASTE-Report results across five representative backbones (all seven with standard deviations in Table~\ref{tab:main_results_full}). STEM leads on mTA, mSA, KEC, and STHR for each backbone in Table~\ref{tab:main_results}. On Qwen2-VL~7B it gains +2.88 mTA over A-MEM and +2.70 KEC over HippoRAG, while on Claude Opus~4.8 and GPT-5.5 it improves KEC by +5.20 and +4.80 points and lowers STHR by 6.20 and 5.20 points. On Qwen2-VL~7B, KEC gains over A-MEM are 4.40 on fMoW and 4.50 on both MIMIC-CXR and ADNI (Table~\ref{tab:domain_results_incremental}). We next test whether the cited observations support individual claims.

\begin{table}[!t]
\centering
\scriptsize
\captionsetup{skip=3pt}
\setlength{\tabcolsep}{1.8pt}
\renewcommand{\arraystretch}{1.00}
\caption{\textbf{HASTE-QA on 200 held-out sites.}}
\label{tab:haste_qa_test}
\resizebox{\columnwidth}{!}{%
\begin{tabular*}{0.535\textwidth}{@{\extracolsep{\fill}}lcccccc@{}}
\toprule
& \textbf{Coverage} & \multicolumn{3}{c}{\textbf{Historical evidence}} & \multicolumn{2}{c}{\textbf{Mean cost}} \\
\cmidrule(lr){2-2}\cmidrule(lr){3-5}\cmidrule(lr){6-7}
\textbf{Policy} & \textbf{KEC}$\uparrow$ & \textbf{Recall}$\uparrow$ & \textbf{Any (\%)}$\uparrow$ & \textbf{All (\%)}$\uparrow$ & \textbf{Calls} & \textbf{In-Tok} \\
\midrule
Recent & 16.35 & 47.83 & 63.33 & \textbf{36.67} & 9.51 & 10,937 \\
Multimodal-RAG & 17.25 & 50.72 & 76.67 & 26.67 & 9.22 & 10,563 \\
HippoMM & 17.55 & \textbf{59.42} & 76.67 & 30.00 & 9.36 & 10,725 \\
\midrule
\textbf{STEM} & \textbf{17.80} & \textbf{59.42} & \textbf{80.00} & \textbf{36.67} & 9.45 & 10,795 \\
\bottomrule
\end{tabular*}
}
\end{table}

\subsection{Evidence and Claim Support}
\label{sec:exp_support}

STEM with Gemma~4~12B compares the reference dates in 52.86\% of cases and reads both states correctly in 43.24\% of those comparisons. Among 30 answers citing both dates together, support rises from 46.67\% to 80.00\% after refining selected local descriptions \emph{post hoc}, with all 66 citation sequences fixed. For instance, a summary of an entire array misses the loss of dark bands in its leftmost columns. Correct citations alone cannot establish what changed.

On the QA test questions with annotated links, STEM retrieves every link for 36.67\% of questions versus 26.67\% for Multimodal-RAG (Table~\ref{tab:haste_qa_test}). Across all test questions, STEM scores 0.55 KEC points above Multimodal-RAG, and matches it on the 137 sites with equal call counts and token use within 5\%.


\begin{figure}[!t]
\centering
\includegraphics[width=\columnwidth]{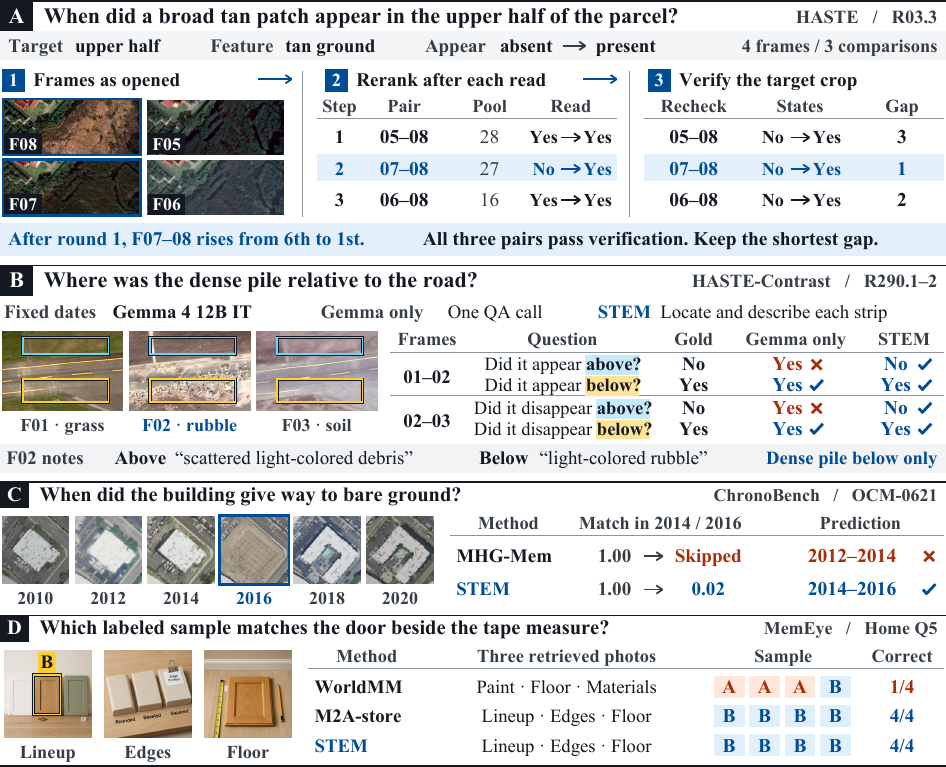}
\caption{\small\textbf{From a question to a supporting interval.} (A) Starting at F08, STEM ranks feasible pairs (Pool), reads the target alongside its neighbor (Read), then checks the target alone (States). Yes means the patch is present. Gap counts observation steps. (B) Quotes excerpt the recorded F02 descriptions for F01--02. (C) Scores measure the match to the 2010 building. (D) Photos follow archive order. Letters identify samples across four option orders. Representative examples. Outlines are added for visualization.}
\label{fig:stem_cases}
\end{figure}

\subsection{Controlled Linguistic Contrasts}
\label{sec:exp_contrasts}

With reference images fixed, STEM achieves 84.76\% joint accuracy on HASTE-Contrast paraphrases, 75.71\% on 140 spatial reversals, and 81.79\% on temporal reversals.

In the shared-reader baseline replay (280 spatial reversals, four per record), joint accuracy is 41.79\% for STEM and 25.00\% for HippoMM. Of STEM's 163 errors, 132 lack a direct comparison and 31 occur among the 148 pairs with one.

A post hoc localization analysis on 52 sites further reveals the sensitivity of spatial reasoning to region localization (Appendix~\ref{app:scope_predicates}).

\subsection{External Benchmarks}
\label{sec:exp_external}

Table~\ref{tab:main_comparison} summarizes the same MemEye and ChronoBench runs detailed in Appendix~\ref{app:external_details}. STEM improves both multiple-choice accuracy and token F1 on MemEye. On OCM, under a shared reader and five-date budget, STEM with the initial-year image retained selects both endpoints on 78.41\% of the 755 questions (Table~\ref{tab:app_ocm_best}) and identifies the exact interval on 46.89\%, compared with 63.44\% and 37.35\% for MHG-Mem, the best memory baseline in this setting. In date-matched comparisons against GeoChrono, STEM scores 68.48\% versus 67.55\% with up to five dates and 73.25\% versus 71.13\% with up to seven (Appendix~\ref{app:ocm}). On OHM, STEM recovers 32.95\% of the 440 full sequences with RGB and 36.59\% with near-infrared input. Over GeoChrono, STEM's exact-sequence gains concentrate on recurrent changes (+9.19 points with RGB and +11.35 with NIR), while full-set exact accuracy is comparable (Appendix~\ref{app:ohm_rgb}--\ref{app:ohm_nir}).

\subsection{Component Ablations}
\label{sec:exp_ablations}

Table~\ref{tab:stem_ablation} reports ablations run separately from the shared-reader comparison in Section~\ref{sec:exp_contrasts}, with the same budget of four images and three comparisons per query.

\noindent\textbf{Grounding.}
Without per-visit descriptions, spatial joint accuracy falls from 41.43\% to 27.50\%.

\noindent\textbf{Reasoning.}
Without segment priority, spatial joint accuracy falls from 41.43\% to 18.21\%. Removing the equality rule lowers temporal joint accuracy by 9.64 points to 34.46\%. Table~\ref{tab:ablation_full_core} tests admission and consolidation at the report level. Appendix~\ref{app:longitudinal_checks} audits individual updates and later answers.

\subsection{Case Study}
\label{sec:case_study}
In Figure~\ref{fig:stem_cases}A, \emph{appear} requires absence followed by presence. The first comparison finds the patch at both visits. Its presence at F08 favors pairs ending there. The short gap then moves F07--08 into first place (Appendix~\ref{app:more_cases}). Checking the target alone changes the readings for F05 and F06 to absent. All three pairs now support appearance, but only F07--08 spans one step. With dates fixed (B), Gemma alone accepts both sides of the road. STEM accepts only \emph{below}. For the 140 fixed-frame spatial reversals in Section~\ref{sec:exp_contrasts}, Gemma alone achieves 21.43\%. In (C), STEM selects 2016 instead of 2020, exposing a drop that MHG-Mem misses with the same five-date budget and decoder. In (D), STEM and M2A-store retrieve the lineup linking the wooden door to B. WorldMM retrieves the floor photo but misses the lineup.

\section{Conclusion}

We introduce HASTE and STEM to study how sparse, irregular visual observations support longitudinal claims and narratives. STEM improves temporal accuracy and key-event coverage on HASTE-Report. Also, it improves multiple-choice accuracy and token F1 on MemEye and exact interval accuracy on ChronoBench. Controlled audits and minimal-pair contrasts further show that retrieving the right frames is insufficient on its own, reliable longitudinal reasoning requires binding referring expressions to consistent spatial footprints across visits and checking whether isolated endpoint states justify the claimed temporal relation.

\section*{Limitations}
Per-visit grounding and verification introduce additional inference costs. The text-based report judge may penalize visually supported details absent from the reference. HASTE-Contrast pairs changing targets with stable neighboring regions, which may introduce region-role priors. Historical evidence annotations cover a subset of HASTE-QA questions. Claim-level QA and linguistic contrasts are evaluated on satellite imagery, while reporting covers all three domains. Conditional memory updates reduce unnecessary overwrites, while reliable correction of earlier interpretations remains challenging.

\section*{Ethics Statement}
We do not redistribute restricted clinical images or patient-level records. All medical trajectories remain governed by the original PhysioNet and ADNI Data Use Agreements; our public release will include only benchmark scripts, trajectory indices, and derived non-identifying annotations.


\bibliography{custom}

\clearpage
\appendix
\onecolumn
\raggedbottom
\setlength{\intextsep}{4pt plus 1pt minus 1pt}
\setlength{\textfloatsep}{6pt plus 1pt minus 1pt}
\setlength{\floatsep}{5pt plus 1pt minus 1pt}
\captionsetup{skip=3pt}
\setcounter{totalnumber}{5}
\phantomsection
\section*{Appendix Contents}
\label{sec:appendix}
\begingroup
\hypersetup{linkcolor=black}
\setlength{\parindent}{0pt}
\newcommand{\appentry}[1]{%
  \par\addvspace{.84em}\noindent
  \textbf{\hyperref[#1]{\makebox[2.6em][l]{\ref*{#1}}\nameref*{#1}}}%
  \nobreak\dotfill\hyperref[#1]{\makebox[2em][r]{\textbf{\pageref*{#1}}}}\par}
\newcommand{\appdetail}[1]{%
  \par\addvspace{.24em}\noindent\hspace*{2.6em}%
  \hyperref[#1]{\makebox[2.8em][l]{\ref*{#1}}\nameref*{#1}}%
  \nobreak\dotfill\hyperref[#1]{\makebox[2em][r]{\pageref*{#1}}}\par}
\newcommand{\appobject}[3]{%
  \par\addvspace{.24em}\noindent\hspace*{2.6em}%
  \hyperref[#1]{#2~\ref*{#1}\quad #3}%
  \nobreak\dotfill\hyperref[#1]{\makebox[2em][r]{\pageref*{#1}}}\par}
\medskip
\hrule
\smallskip
\textit{Section}\hfill\textit{Page}\par
\appentry{app:more_cases}
\appobject{fig:more_cases}{Figure}{Evidence traces and failure cases}
\appentry{app:full_report}
\appobject{tab:main_results_full}{Table}{Report quality and inference cost across seven backbones}
\appentry{app:external_details}
\appdetail{app:memeye}
\appdetail{app:ocm}
\appdetail{app:ohm_rgb}
\appdetail{app:ohm_nir}
\appentry{app:report_analysis}
\begingroup
\appdetail{app:scope_predicates}
\appdetail{app:longitudinal_checks}
\endgroup
\appdetail{app:report_components}
\appdetail{app:context_scaling}
\appdetail{app:domain_comparison}
\appdetail{app:human_judge_agreement}
\appdetail{app:haste_metrics}
\appentry{app:stem-prompts}
\appdetail{app:report_prompts}
\appdetail{app:qa_prompts}
\appdetail{app:contrast_prompts}
\appdetail{app:judge_prompts}
\bigskip
\hrule
\endgroup
\section{Additional Case Studies}
\label{app:more_cases}

Figure~\ref{fig:more_cases} supplements Section~\ref{sec:case_study} with intermediate reasoning traces and representative failure modes across all evaluated suites. Specifically, panel~(E) contrasts linguistic edit sensitivity under fixed frames on HASTE-Contrast; panels~(F--G) dissect STEM's candidate reranking dynamics and local crop-reading failures on HASTE-QA; panels~(H--K) illustrate boundary refinement and multi-transition recovery on ChronoBench (OCM and OHM); and panels~(L--M) demonstrate fine-grained visual evidence retrieval and option-order stability on MemEye.
(E) Contrast is the brightness spread of the selected columns divided by that of the array. Gemma alone and STEM respectively solve 120 and 178 of 210 paraphrase pairs and 138 and 229 of 280 temporal reversals. (F) With the first read fixed, we remove the short-gap bonus only for the second ranking. The two query edits change retrieval only. We score the original claim. (G) The separate search reader accepts residual soil as a broad patch on both dates. (H--I) Dates are matched. (J--K) V, N and B denote vegetation, non-vegetated surface and buildings. Both methods know the final class. STEM uses NIR views and GeoChrono uses spectral statistics. (L--M) Checks mark retrieved photos. Scores cover four option orders.

\begingroup
\setlength{\intextsep}{4pt}

\begin{figure}[!p]
\centering
\includegraphics[width=\linewidth,height=.945\textheight,keepaspectratio]{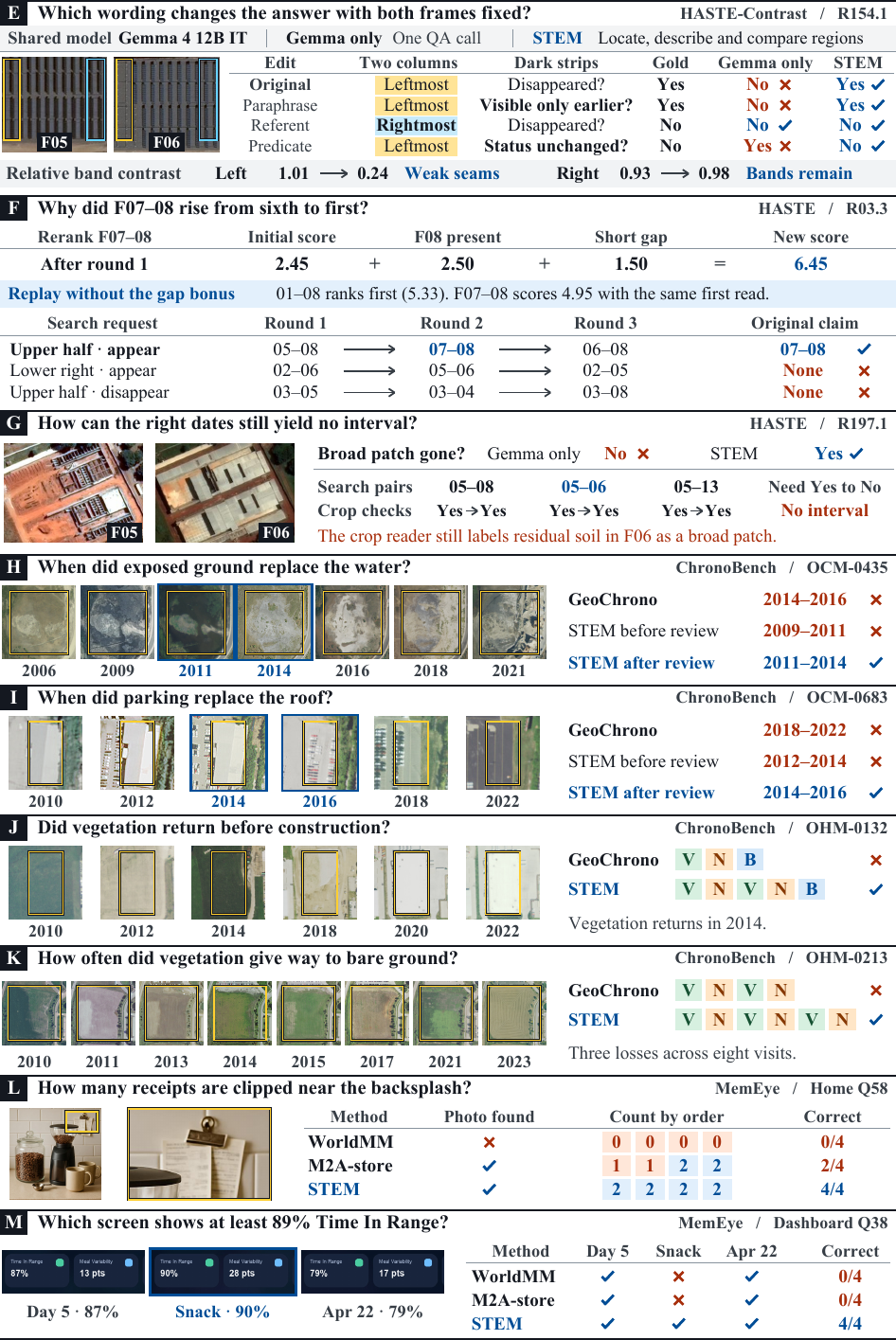}
\caption{\small\textbf{Intermediate evidence and failure cases.}}
\label{fig:more_cases}
\end{figure}

\endgroup
\clearpage
\section{Full HASTE-Report Results}
\label{app:full_report}
\begingroup
\small

Table~\ref{tab:main_results_full} presents the complete HASTE-Report evaluation across all seven backbones---extending Table~\ref{tab:main_results} with LLaVA-1.5 and Qwen-VL-Chat, surface overlap metrics (BLEU-4, ROUGE-L, METEOR, BERTScore-F1), execution success rate (SR), peak two-GPU VRAM (IPV), and standard deviations over three independent seeded runs.
Three patterns stand out.
First, STEM's gains hold uniformly across model scales and generations: even on weaker backbones such as LLaVA-1.5, STEM raises mTA from 1.99 (Vanilla) and 36.50 (HippoRAG) to 44.82, and nearly doubles KEC over HippoRAG (39.60 vs.\ 20.05) while cutting severe hallucinations (STHR) to 56.18\%.
Second, improvements are consistent across both lexical/semantic overlap metrics and longitudinal reasoning metrics, with tight standard deviations across seeds.
Third, STEM maintains bounded memory overhead and near-perfect execution reliability: under dynamic visual-token allocation on Qwen2-VL, Vanilla and Sliding Window suffer frequent out-of-memory failures (11.33\% and 36.30\% SR), whereas STEM achieves 99.80\% SR at 18.80\,GB peak VRAM---lower than all graph- and agent-based memory baselines.

\begin{table}[!ht]
\centering
\scriptsize
\setlength{\tabcolsep}{1.5pt}
\renewcommand{\arraystretch}{0.90}
\resizebox{\textwidth}{!}{%
\begin{tabular}{c l c c c c c c c c c c c}
\toprule
\textbf{VLM} &
\textbf{Strategy} &
\textbf{B-4}$\uparrow$ &
\textbf{R-L}$\uparrow$ &
\textbf{MET.}$\uparrow$ &
\textbf{IPV}$\downarrow$ &
\textbf{SR (\%)}$\uparrow$ &
\textbf{BS-F1}$\uparrow$ &
\textbf{mTA}$\uparrow$ &
\textbf{mSA}$\uparrow$ &
\textbf{mLC}$\uparrow$ &
\textbf{KEC}$\uparrow$ &
\textbf{STHR}$\downarrow$ \\
\midrule

\multirow{9}{*}{LLaVA-1.5}
& Vanilla
& \ms{0.53}{0.01} & \ms{10.18}{0.14} & \ms{9.92}{0.10} & \ms{23.87}{0.47}
& \ms{90.90}{1.21} & \ms{84.22}{1.12} & \ms{1.99}{0.03} & \ms{7.60}{0.11}
& \ms{1.38}{0.02} & \ms{2.12}{0.03} & \ms{81.87}{1.81} \\

& Sliding~\citep{xiao2023streaming}
& \ms{2.19}{0.03} & \ms{13.49}{0.22} & \ms{18.11}{0.31} & \bms{14.73}{0.21}
& \ms{99.43}{0.98} & \ms{83.63}{1.27} & \ms{17.06}{0.30} & \ms{15.60}{0.23}
& \ms{1.90}{0.03} & \ms{10.75}{0.24} & \ms{85.35}{1.44} \\

& BGE-m3~\citep{chen2024bgem3}
& \ms{1.03}{0.02} & \ms{14.54}{0.22} & \ms{14.45}{0.29} & \ms{17.13}{0.25}
& \ms{98.33}{1.21} & \ms{84.18}{1.08} & \ms{6.53}{0.11} & \ms{11.39}{0.28}
& \ms{1.52}{0.03} & \ms{3.27}{0.05} & \ms{76.04}{1.20} \\

& V-RAG~\citep{chen2025document}
& \ms{0.80}{0.03} & \ms{14.33}{0.24} & \ms{13.70}{0.23} & \ms{15.20}{0.26}
& \bms{100.00}{0.00} & \ms{84.49}{1.20} & \ms{11.43}{0.26} & \ms{12.05}{0.17}
& \ms{1.89}{0.06} & \ms{4.55}{0.08} & \ms{77.17}{1.20} \\

& MemGPT~\citep{packer2023memgpt}
& \ms{0.72}{0.02} & \ms{14.64}{0.29} & \ms{14.15}{0.27} & \ms{15.43}{0.15}
& \bms{100.00}{0.00} & \ms{84.44}{1.09} & \ms{14.57}{0.24} & \ms{13.76}{0.21}
& \ms{1.91}{0.04} & \ms{6.31}{0.14} & \ms{74.03}{1.53} \\

& GraphRAG~\citep{edge2024graphrag}
& \ms{2.94}{0.09} & \ms{13.52}{0.22} & \ms{26.83}{0.46} & \ms{15.63}{0.21}
& \ms{99.63}{0.64} & \ms{85.19}{1.17} & \ms{31.83}{0.57} & \ms{23.41}{0.34}
& \ms{2.12}{0.03} & \ms{18.37}{0.39} & \ms{71.78}{0.98} \\

& HippoRAG~\citep{gutierrez2024hipporag}
& \ms{3.33}{0.06} & \ms{14.73}{0.22} & \ms{22.05}{0.25} & \ms{16.03}{0.15}
& \ms{99.27}{1.27} & \ms{85.04}{1.17} & \ms{36.50}{0.79} & \ms{25.31}{0.54}
& \ms{2.61}{0.07} & \ms{20.05}{0.22} & \ms{65.83}{1.03} \\

& A-MEM~\citep{xu2025amem}
& \ms{3.74}{0.08} & \ms{15.56}{0.24} & \ms{25.39}{0.45} & \ms{15.50}{0.26}
& \ms{99.63}{0.64} & \ms{85.36}{1.17} & \ms{29.59}{0.53} & \ms{26.39}{0.38}
& \ms{2.74}{0.03} & \ms{23.20}{0.35} & \ms{62.39}{1.51} \\

& STEM
& \bms{4.54}{0.06} & \bms{16.76}{0.27} & \bms{27.48}{0.37} & \ms{15.20}{0.26}
& \ms{99.80}{0.35} & \bms{85.97}{1.31} & \bms{44.82}{0.50} & \bms{36.43}{0.41}
& \bms{2.99}{0.06} & \bms{39.60}{0.69} & \bms{56.18}{1.40} \\

\midrule

\multirow{9}{*}{InternVL2}
& Vanilla
& \ms{2.49}{0.05} & \ms{13.64}{0.24} & \ms{24.48}{0.43} & \ms{38.00}{0.44}
& \ms{99.80}{0.35} & \ms{81.07}{1.32} & \ms{27.26}{0.52} & \ms{19.08}{0.45}
& \ms{2.28}{0.07} & \ms{10.64}{0.09} & \ms{63.74}{0.61} \\

& Sliding~\citep{xiao2023streaming}
& \ms{1.16}{0.03} & \ms{9.72}{0.18} & \ms{22.15}{0.29} & \bms{16.90}{0.46}
& \ms{98.17}{1.27} & \ms{83.88}{1.27} & \ms{24.53}{0.53} & \ms{20.50}{0.29}
& \ms{2.02}{0.04} & \ms{16.08}{0.30} & \ms{80.81}{1.27} \\

& BGE-m3~\citep{chen2024bgem3}
& \ms{2.51}{0.07} & \ms{13.61}{0.28} & \ms{23.30}{0.33} & \ms{23.07}{0.15}
& \ms{99.63}{0.64} & \ms{84.39}{1.15} & \ms{26.85}{0.54} & \ms{20.39}{0.28}
& \ms{2.32}{0.05} & \ms{12.47}{0.28} & \ms{66.87}{1.12} \\

& V-RAG~\citep{chen2025document}
& \ms{2.59}{0.06} & \ms{13.56}{0.23} & \ms{24.17}{0.39} & \ms{17.83}{0.25}
& \ms{99.27}{1.27} & \ms{84.70}{1.28} & \ms{25.02}{0.50} & \ms{20.96}{0.42}
& \ms{2.42}{0.03} & \ms{14.86}{0.28} & \ms{71.13}{1.18} \\

& MemGPT~\citep{packer2023memgpt}
& \ms{2.66}{0.07} & \ms{13.84}{0.17} & \ms{24.24}{0.42} & \ms{18.50}{0.40}
& \ms{99.63}{0.64} & \ms{84.75}{1.23} & \ms{30.03}{0.40} & \ms{21.60}{0.50}
& \ms{2.46}{0.03} & \ms{14.82}{0.33} & \ms{69.74}{1.15} \\

& GraphRAG~\citep{edge2024graphrag}
& \ms{3.35}{0.07} & \ms{15.84}{0.31} & \ms{22.97}{0.44} & \ms{18.60}{0.26}
& \ms{99.63}{0.64} & \ms{85.05}{1.20} & \ms{39.76}{0.58} & \ms{28.62}{0.44}
& \ms{2.60}{0.04} & \ms{25.51}{0.57} & \ms{58.30}{1.45} \\

& HippoRAG~\citep{gutierrez2024hipporag}
& \ms{3.59}{0.05} & \ms{14.46}{0.24} & \ms{26.40}{0.23} & \ms{17.90}{0.10}
& \bms{100.00}{0.00} & \ms{84.60}{1.31} & \ms{39.43}{0.63} & \ms{29.67}{0.48}
& \ms{3.04}{0.03} & \ms{25.16}{0.47} & \ms{59.89}{1.27} \\

& A-MEM~\citep{xu2025amem}
& \ms{3.70}{0.03} & \ms{14.53}{0.25} & \ms{24.79}{0.22} & \ms{18.33}{0.40}
& \ms{99.27}{1.27} & \ms{85.56}{1.25} & \ms{41.77}{1.02} & \ms{32.85}{0.84}
& \ms{3.04}{0.05} & \ms{31.68}{0.53} & \ms{55.28}{0.46} \\

& STEM
& \bms{4.78}{0.09} & \bms{16.92}{0.24} & \bms{27.38}{0.43} & \ms{17.10}{0.36}
& \bms{100.00}{0.00} & \bms{85.70}{1.17} & \bms{45.87}{0.69} & \bms{38.73}{0.43}
& \bms{3.10}{0.06} & \bms{41.20}{0.64} & \bms{49.53}{1.32} \\

\midrule

\multirow{9}{*}{Qwen-VL-Chat}
& Vanilla
& \ms{1.19}{0.04} & \ms{12.83}{0.20} & \ms{14.87}{0.26} & \ms{32.03}{0.59}
& \ms{98.57}{1.69} & \ms{83.84}{1.22} & \ms{11.91}{0.16} & \ms{10.05}{0.22}
& \ms{1.78}{0.03} & \ms{3.56}{0.06} & \ms{56.24}{0.84} \\

& Sliding~\citep{xiao2023streaming}
& \ms{2.25}{0.03} & \ms{12.70}{0.34} & \ms{17.10}{0.30} & \ms{20.37}{0.31}
& \ms{99.27}{1.27} & \ms{83.55}{1.22} & \ms{16.41}{0.34} & \ms{14.69}{0.25}
& \ms{1.86}{0.04} & \ms{8.65}{0.14} & \bms{47.24}{0.76} \\

& BGE-m3~\citep{chen2024bgem3}
& \ms{1.45}{0.04} & \ms{14.09}{0.23} & \ms{18.68}{0.40} & \ms{23.13}{0.40}
& \ms{99.43}{0.98} & \ms{84.43}{1.08} & \ms{30.03}{0.41} & \ms{19.92}{0.34}
& \ms{1.90}{0.02} & \ms{11.33}{0.26} & \ms{66.95}{1.39} \\

& V-RAG~\citep{chen2025document}
& \ms{0.93}{0.03} & \ms{13.72}{0.21} & \ms{16.64}{0.34} & \ms{21.17}{0.40}
& \ms{99.27}{1.27} & \ms{84.55}{1.19} & \ms{21.30}{0.34} & \ms{13.43}{0.30}
& \ms{2.02}{0.03} & \ms{7.82}{0.12} & \ms{54.75}{1.02} \\

& MemGPT~\citep{packer2023memgpt}
& \ms{1.14}{0.03} & \ms{14.01}{0.21} & \ms{16.45}{0.30} & \ms{21.10}{0.26}
& \ms{99.63}{0.64} & \ms{84.72}{1.05} & \ms{25.92}{0.35} & \ms{15.95}{0.22}
& \ms{2.22}{0.04} & \ms{10.83}{0.19} & \ms{58.99}{0.72} \\

& GraphRAG~\citep{edge2024graphrag}
& \ms{2.41}{0.08} & \ms{15.55}{0.22} & \ms{21.28}{0.40} & \ms{20.60}{0.36}
& \ms{99.63}{0.64} & \ms{84.93}{1.13} & \ms{29.81}{0.71} & \ms{23.36}{0.57}
& \ms{2.39}{0.05} & \ms{26.84}{0.41} & \ms{53.71}{1.28} \\

& HippoRAG~\citep{gutierrez2024hipporag}
& \ms{3.48}{0.06} & \ms{16.35}{0.29} & \ms{21.89}{0.31} & \ms{20.77}{0.06}
& \bms{100.00}{0.00} & \ms{85.05}{1.28} & \ms{32.88}{0.66} & \ms{31.65}{0.46}
& \ms{2.61}{0.06} & \ms{30.86}{0.84} & \ms{54.89}{1.23} \\

& A-MEM~\citep{xu2025amem}
& \ms{3.28}{0.07} & \bms{17.02}{0.23} & \ms{25.37}{0.53} & \ms{20.63}{0.32}
& \ms{99.43}{0.98} & \ms{85.17}{1.04} & \ms{35.78}{0.46} & \ms{30.00}{0.40}
& \ms{2.64}{0.02} & \ms{32.10}{0.62} & \ms{58.15}{1.21} \\

& STEM
& \bms{4.68}{0.13} & \ms{16.65}{0.18} & \bms{27.38}{0.55} & \bms{19.77}{0.15}
& \bms{100.00}{0.00} & \bms{85.77}{1.22} & \bms{39.82}{0.80} & \bms{35.04}{0.52}
& \bms{2.93}{0.05} & \bms{34.39}{0.49} & \ms{52.42}{0.70} \\

\midrule

\multirow{9}{*}{Qwen2-VL}
& Vanilla
& \ms{3.21}{0.10} & \ms{13.29}{0.20} & \ms{24.16}{0.42} & OOM
& \ms{11.33}{0.21} & \ms{84.58}{1.13} & \ms{28.27}{0.48} & \ms{17.47}{0.44}
& \ms{1.82}{0.02} & \ms{7.11}{0.09} & \ms{78.81}{1.13} \\

& Sliding~\citep{xiao2023streaming}
& \ms{2.07}{0.06} & \ms{12.39}{0.23} & \ms{21.80}{0.49} & OOM
& \ms{36.30}{0.85} & \ms{83.85}{1.02} & \ms{31.90}{0.61} & \ms{24.41}{0.33}
& \ms{2.19}{0.03} & \ms{19.07}{0.43} & \ms{67.25}{0.98} \\

& BGE-m3~\citep{chen2024bgem3}
& \ms{2.96}{0.06} & \ms{14.48}{0.20} & \ms{22.59}{0.38} & \ms{21.07}{0.32}
& \bms{99.80}{0.35} & \ms{84.87}{1.28} & \ms{27.95}{0.44} & \ms{22.59}{0.26}
& \ms{2.40}{0.07} & \ms{14.18}{0.30} & \ms{58.03}{1.06} \\

& V-RAG~\citep{chen2025document}
& \ms{3.05}{0.07} & \ms{14.21}{0.23} & \ms{22.77}{0.31} & \ms{19.03}{0.32}
& \bms{99.80}{0.35} & \ms{84.78}{1.24} & \ms{28.58}{0.34} & \ms{22.22}{0.44}
& \ms{2.53}{0.04} & \ms{15.39}{0.17} & \ms{56.62}{1.00} \\

& MemGPT~\citep{packer2023memgpt}
& \ms{3.14}{0.03} & \ms{14.50}{0.19} & \ms{22.95}{0.44} & \ms{19.20}{0.20}
& \ms{99.63}{0.64} & \ms{84.85}{1.24} & \ms{32.60}{0.29} & \ms{23.22}{0.38}
& \ms{2.51}{0.05} & \ms{16.39}{0.24} & \ms{56.93}{1.48} \\

& GraphRAG~\citep{edge2024graphrag}
& \ms{3.80}{0.09} & \ms{14.60}{0.27} & \ms{24.36}{0.34} & \ms{19.70}{0.36}
& \bms{99.80}{0.35} & \ms{84.99}{1.22} & \ms{40.43}{0.52} & \ms{24.58}{0.39}
& \bms{3.06}{0.05} & \ms{23.96}{0.46} & \ms{58.00}{1.59} \\

& HippoRAG~\citep{gutierrez2024hipporag}
& \ms{4.01}{0.05} & \ms{15.89}{0.26} & \ms{25.95}{0.11} & \ms{19.70}{0.30}
& \ms{99.63}{0.64} & \ms{84.78}{1.27} & \ms{41.09}{0.87} & \ms{30.44}{0.55}
& \ms{2.60}{0.07} & \ms{36.55}{0.82} & \ms{54.24}{0.97} \\

& A-MEM~\citep{xu2025amem}
& \ms{2.99}{0.06} & \ms{13.96}{0.19} & \ms{26.80}{0.55} & \ms{19.70}{0.40}
& \ms{99.63}{0.64} & \ms{84.47}{1.31} & \ms{41.57}{0.78} & \ms{32.05}{0.64}
& \ms{3.01}{0.04} & \ms{34.81}{0.77} & \ms{58.26}{0.48} \\

& STEM
& \bms{4.78}{0.06} & \bms{16.95}{0.33} & \bms{27.58}{0.44} & \bms{18.80}{0.36}
& \bms{99.80}{0.35} & \bms{86.00}{1.30} & \bms{44.45}{0.68} & \bms{36.86}{0.50}
& \ms{3.04}{0.04} & \bms{39.25}{0.80} & \bms{53.28}{1.21} \\

\midrule

\multirow{9}{*}{Gemma 4 12B}
& Vanilla
& \ms{4.05}{0.09} & \ms{15.88}{0.25} & \ms{26.35}{0.40} & \ms{45.20}{0.62}
& \ms{72.40}{1.35} & \ms{85.92}{0.92} & \ms{37.10}{0.62} & \ms{29.84}{0.54}
& \ms{2.71}{0.05} & \ms{28.40}{0.61} & \ms{59.10}{1.07} \\

& Sliding~\citep{xiao2023streaming}
& \ms{4.21}{0.07} & \ms{16.18}{0.21} & \ms{26.72}{0.38} & \ms{31.60}{0.48}
& \ms{97.60}{0.75} & \ms{86.08}{0.88} & \ms{39.05}{0.58} & \ms{31.72}{0.49}
& \ms{2.84}{0.04} & \ms{31.65}{0.55} & \ms{54.30}{0.92} \\

& BGE-m3~\citep{chen2024bgem3}
& \ms{3.88}{0.08} & \ms{15.97}{0.20} & \ms{25.92}{0.39} & \ms{28.70}{0.41}
& \ms{99.47}{0.61} & \ms{85.96}{0.91} & \ms{36.72}{0.51} & \ms{30.18}{0.43}
& \ms{2.86}{0.05} & \ms{28.95}{0.48} & \ms{51.80}{1.00} \\

& V-RAG~\citep{chen2025document}
& \ms{4.03}{0.07} & \ms{16.22}{0.23} & \ms{26.18}{0.34} & \bms{27.30}{0.38}
& \ms{99.67}{0.58} & \ms{86.15}{0.86} & \ms{38.26}{0.48} & \ms{30.92}{0.46}
& \ms{2.96}{0.04} & \ms{30.62}{0.45} & \ms{49.70}{0.88} \\

& MemGPT~\citep{packer2023memgpt}
& \ms{4.25}{0.06} & \ms{16.48}{0.19} & \ms{26.67}{0.42} & \ms{27.80}{0.34}
& \ms{99.60}{0.64} & \ms{86.28}{0.89} & \ms{40.55}{0.46} & \ms{32.68}{0.41}
& \ms{3.03}{0.04} & \ms{32.85}{0.50} & \ms{48.90}{1.05} \\

& GraphRAG~\citep{edge2024graphrag}
& \ms{4.52}{0.09} & \ms{16.76}{0.27} & \ms{27.32}{0.44} & \ms{29.10}{0.40}
& \ms{99.73}{0.46} & \ms{86.53}{0.94} & \ms{43.12}{0.66} & \ms{35.26}{0.52}
& \ms{3.18}{0.05} & \ms{36.48}{0.63} & \ms{46.80}{1.11} \\

& HippoRAG~\citep{gutierrez2024hipporag}
& \ms{4.71}{0.08} & \ms{17.12}{0.24} & \ms{27.84}{0.37} & \ms{28.50}{0.36}
& \ms{99.80}{0.35} & \ms{86.67}{0.95} & \ms{44.18}{0.79} & \ms{37.40}{0.57}
& \ms{3.25}{0.06} & \ms{41.30}{0.76} & \ms{43.90}{0.94} \\

& A-MEM~\citep{xu2025amem}
& \ms{4.63}{0.07} & \ms{17.34}{0.26} & \ms{28.08}{0.48} & \ms{28.10}{0.42}
& \ms{99.67}{0.58} & \ms{86.72}{0.93} & \ms{43.76}{0.72} & \ms{38.05}{0.61}
& \ms{3.31}{0.05} & \ms{39.84}{0.71} & \ms{45.10}{0.86} \\

& STEM
& \bms{5.08}{0.08} & \bms{17.93}{0.28} & \bms{28.86}{0.43} & \ms{27.40}{0.37}
& \bms{99.87}{0.23} & \bms{87.08}{0.97} & \bms{47.75}{0.68} & \bms{40.68}{0.56}
& \bms{3.34}{0.04} & \bms{44.00}{0.74} & \bms{40.80}{0.89} \\

\midrule

\multirow{2}{*}{Claude Opus 4.8}
& Vanilla
& \ms{5.10}{0.08} & \ms{18.42}{0.26} & \ms{29.36}{0.39} & API
& \bms{100.00}{0.00} & \ms{87.84}{0.58} & \ms{50.65}{0.71} & \ms{43.90}{0.62}
& \ms{3.63}{0.05} & \ms{47.20}{0.76} & \ms{35.80}{0.91} \\

& STEM
& \bms{5.62}{0.09} & \bms{19.31}{0.24} & \bms{30.42}{0.41} & API
& \bms{100.00}{0.00} & \bms{88.38}{0.61} & \bms{55.05}{0.66} & \bms{48.12}{0.55}
& \bms{3.92}{0.04} & \bms{52.40}{0.72} & \bms{29.60}{0.84} \\

\midrule

\multirow{2}{*}{GPT-5.5}
& Vanilla
& \ms{5.18}{0.07} & \ms{18.66}{0.22} & \ms{29.61}{0.36} & API
& \bms{100.00}{0.00} & \ms{88.03}{0.55} & \ms{51.40}{0.64} & \ms{44.55}{0.60}
& \ms{3.58}{0.05} & \ms{48.10}{0.70} & \ms{35.20}{0.88} \\

& STEM
& \bms{5.72}{0.08} & \bms{19.57}{0.25} & \bms{30.73}{0.38} & API
& \bms{100.00}{0.00} & \bms{88.61}{0.57} & \bms{55.50}{0.62} & \bms{48.85}{0.58}
& \bms{3.88}{0.04} & \bms{52.90}{0.68} & \bms{30.00}{0.79} \\

\bottomrule
\end{tabular}%
}
\normalsize
\caption[Full main results across all backbones.]{
Full results on long-horizon abductive reasoning across five open-weight backbone VLMs and two API-based backbone models. The compared memory and retrieval baselines are Sliding Window~\citep{xiao2023streaming}, BGE-m3~\citep{chen2024bgem3}, V-RAG~\citep{chen2025document}, MemGPT~\citep{packer2023memgpt}, GraphRAG~\citep{edge2024graphrag}, HippoRAG~\citep{gutierrez2024hipporag}, and A-MEM~\citep{xu2025amem}. Values are reported as mean (standard deviation) across three independent seeded runs. B-4, R-L, BS-F1, SR, and IPV denote BLEU-4, ROUGE-L, BERTScore-F1, Success Rate (\%), and aggregate two-GPU Inference Peak VRAM (GB), respectively. Standard deviations for SR are expressed in percentage points. Higher is better for all metrics except IPV and STHR. OOM denotes out-of-memory, and API indicates that local peak-VRAM measurement is not applicable. Qwen2-VL dynamically allocates visual tokens according to image resolution, whereas LLaVA-1.5 and InternVL2 impose more bounded visual-token budgets through fixed-resolution encoding or tiled token reduction, making Qwen2-VL more susceptible to full-context OOM under the same hardware budget. Best mean results within each backbone are shown in bold.
}
\label{tab:main_results_full}
\end{table}
\FloatBarrier

\clearpage
\endgroup

\section{Detailed Dataset-wise Results}
\label{app:external_details}
\begingroup
\setlength{\aboverulesep}{1.25pt}
\setlength{\belowrulesep}{1.25pt}
\setlength{\intextsep}{3pt}
\fontsize{9}{10.1}\selectfont
\captionsetup{font=footnotesize,skip=2pt}
We report dataset-specific results with methods as rows and evaluation metrics as columns. On MemEye and ChronoBench, V-RAG is a local baseline using image and text similarity. Metrics marked with $\uparrow$ are better when larger; metrics marked with $\downarrow$ are better when smaller. Unless otherwise noted, score values are percentages.

\subsection{MemEye}
\label{app:memeye}

Table~\ref{tab:app_memeye_full} reports the complete breakdown on MemEye across answering, retrieval, and permutation-robustness metrics.
STEM leads on overall multiple-choice accuracy (59.84\%), open-ended generation (37.25\% Token F1 and 30.98\% BLEU-1), and all retrieval indicators, outperforming the strongest baseline (M2A-store) by +6.19 points on Hit@3 (79.51\% vs.\ 73.32\%) and +2.87 points on P@3 (38.72\% vs.\ 35.85\%).
Crucially, STEM delivers the highest evidence completeness (45.61\% Retrieved/All), joint accuracy when all reference images are supplied (28.37\%), and four-permutation consistency (47.17\% All-4).
We note that STEM's unweighted Macro score (57.29\%) trails M2A-store (62.50\%); error inspection suggests that STEM's stricter compatibility gating is slightly more conservative on sparse or low-frequency categories, trading marginal recall on small subsets for substantially higher overall retrieval precision and answer stability.

\begin{table}[!ht]
\centering
\caption{Complete MemEye results. The retrieval columns are computed using the images actually supplied to the reader.}
\label{tab:app_memeye_full}
\scriptsize
\setlength{\tabcolsep}{2.6pt}
\renewcommand{\arraystretch}{.91}
\resizebox{\textwidth}{!}{%
\begin{tabular}{lcccccccccc}
\toprule
\textbf{Method} & MCQ $\uparrow$ & Token F1 $\uparrow$ & BLEU-1 $\uparrow$ & Macro $\uparrow$ & Hit@3 $\uparrow$ & nDCG@3 $\uparrow$ & P@3 $\uparrow$ & Retrieved $\uparrow$ & Joint $\uparrow$ & All-4 $\uparrow$ \\
\midrule
A-MEM~\citep{xu2025amem} & 52.36 & 33.23 & 26.75 & 53.61 & 62.80 & 36.55 & 29.38 & 31.93 & 19.07 & 38.54 \\
DualMem-a75-retrieval~\citep{tang2026dmv} & 56.20 & 32.74 & 26.59 & 60.60 & 69.81 & 47.61 & 35.40 & 42.81 & 26.62 & 39.89 \\
G-Memory~\citep{zhang2025gmemory} & 53.57 & 31.45 & 25.17 & 60.43 & 66.31 & 41.69 & 31.54 & 37.54 & 22.10 & 39.62 \\
HippoMM~\citep{lin2025hippomm} & 47.30 & 27.24 & 21.55 & 50.81 & 55.80 & 34.08 & 26.59 & 29.82 & 17.65 & 33.69 \\
M2A-store~\citep{feng2026m2a} & 58.09 & 34.54 & 28.16 & \textbf{62.50} & 73.32 & 47.85 & 35.85 & 42.81 & 27.09 & 43.94 \\
M3-Agent~\citep{long2025m3agent} & 57.68 & 32.79 & 26.21 & 57.95 & 67.65 & 44.36 & 32.97 & 40.00 & 24.66 & 43.40 \\
MHG-Mem~\citep{tang2026mhgmem} & 57.35 & 33.05 & 26.42 & 60.44 & 66.31 & 42.40 & 32.08 & 37.89 & 23.38 & 44.47 \\
MIRIX-typed~\citep{wang2025mirix} & 53.10 & 32.81 & 26.57 & 56.83 & 61.46 & 39.29 & 29.47 & 34.39 & 20.96 & 39.62 \\
MMA-retrieval~\citep{lu2026mma} & 46.97 & 29.50 & 24.36 & 51.77 & 51.48 & 34.83 & 23.99 & 26.67 & 17.05 & 32.61 \\
V-RAG~\citep{chen2025document} & 57.01 & 32.48 & 26.03 & 62.06 & 68.73 & 45.11 & 33.69 & 41.05 & 24.80 & 42.86 \\
Omni-SimpleMem-BM25~\citep{liu2026omnisimplemem} & 54.78 & 30.79 & 24.14 & 57.19 & 68.19 & 44.34 & 33.69 & 40.35 & 24.46 & 40.97 \\
WorldMM~\citep{yeo2025worldmm} & 58.15 & 32.37 & 25.65 & 61.13 & 69.00 & 45.56 & 34.68 & 40.70 & 26.15 & 44.47 \\
BM25~\citep{robertson2009bm25} & 51.55 & 28.91 & 22.55 & 52.08 & 65.50 & 39.43 & 30.82 & 35.79 & 22.84 & 40.70 \\
MiniLM~\citep{wang2020minilm} & 53.17 & 32.09 & 25.48 & 59.14 & 65.50 & 40.32 & 30.73 & 36.14 & 21.97 & 38.54 \\
\midrule
\textbf{STEM} & \textbf{59.84} & \textbf{37.25} & \textbf{30.98} & 57.29 & \textbf{79.51} & \textbf{50.22} & \textbf{38.72} & \textbf{45.61} & \textbf{28.37} & \textbf{47.17} \\
\bottomrule
\end{tabular}%
}
\par\vspace{2pt}
\begin{minipage}{\textwidth}
\footnotesize
MCQ denotes multiple-choice accuracy. Token F1 and BLEU-1 evaluate open-ended answers. Hit@3, nDCG@3, and P@3 measure retrieval quality. Retrieved reports evidence completeness (all reference images supplied); Joint is correct answering with all reference images supplied; All-4 is accuracy across all four option permutations. MiniLM uses \texttt{all-MiniLM-L6-v2}.
\end{minipage}
\end{table}

\subsection{OCM}
\label{app:ocm}

Table~\ref{tab:app_ocm_best} separates reference endpoint coverage from interval accuracy on 755 questions. The first block uses a shared reader and a five-date budget. STEM-window can omit the initial-year image, whereas STEM-anchor5 retains it alongside the other retrieval methods. In separate date-matched comparisons where each system uses its own reader and inference procedure, STEM scores 68.48\% versus 67.55\% for GeoChrono with up to five dates (+0.93 points, paired trajectory bootstrap 95\% CI $[-2.90,4.60]$). With up to seven matched dates, both systems receive both reference endpoints on 744 questions, achieving 74.33\% (STEM) versus 72.18\% (GeoChrono) with neither solving the remaining 11 questions (+2.12 points overall, 95\% CI $[-1.86,6.26]$). GeoChrono's native full-history RGB configuration uses the complete sequence and scores 74.97\%.

\begin{table}[!ht]
\centering
\caption{ChronoBench OCM results (\%). Exact and Abstain use all 755 questions. Both counts questions with both reference endpoint years in the input. Endpoint R uses all 1,510 endpoints. Exact $\mid$ Both measures accuracy among questions counted in Both. Bold marks the highest score in each accuracy column under the bounded-date protocols.}
\label{tab:app_ocm_best}
\scriptsize
\setlength{\tabcolsep}{2pt}
\renewcommand{\arraystretch}{.91}
\begin{tabular*}{\linewidth}{@{\extracolsep{\fill}}lccccc@{}}
\toprule
\textbf{Method} & Exact $\uparrow$ & Both $\uparrow$ &
Endpoint R $\uparrow$ & Exact $\mid$ Both $\uparrow$ &
Abstain $\downarrow$ \\
\midrule
\multicolumn{6}{@{}l}{\textit{Shared five-date retrieval protocol}} \\

V-RAG~\citep{chen2025document}
& 31.66 & 55.50 & 75.43 & 57.04 & 0.26 \\

DualMem-a75-retrieval~\citep{tang2026dmv}
& 32.98 & 57.22 & 75.96 & 57.64 & 0.00 \\

M2A-store~\citep{feng2026m2a}
& 30.20 & 56.82 & 75.50 & 53.15 & 0.00 \\

MMA-retrieval~\citep{lu2026mma}
& 32.32 & 51.66 & 72.45 & 62.56 & 0.26 \\

MIRIX-typed~\citep{wang2025mirix}
& 29.54 & 54.57 & 73.31 & 54.13 & 0.40 \\

Omni-SimpleMem-BM25~\citep{liu2026omnisimplemem}
& 28.21 & 53.38 & 71.66 & 52.85 & 0.13 \\

A-MEM~\citep{xu2025amem}
& 31.66 & 58.01 & 75.43 & 54.57 & 0.26 \\

HippoMM~\citep{lin2025hippomm}
& 35.23 & 61.99 & 78.94 & 56.84 & 0.00 \\

G-Memory~\citep{zhang2025gmemory}
& 31.26 & 57.88 & 74.04 & 54.00 & 0.00 \\

WorldMM~\citep{yeo2025worldmm}
& 32.72 & 58.94 & 76.03 & 55.51 & 0.26 \\

M3-Agent~\citep{long2025m3agent}
& 31.92 & 54.30 & 74.77 & 58.78 & 0.26 \\

MHG-Mem~\citep{tang2026mhgmem}
& 37.35 & 63.44 & 79.54 & 58.87 & 0.26 \\

LongEarth-Seek~\citep{ding2026longearthseek}
& 32.45 & 56.16 & 75.76 & 57.78 & 0.26 \\

STEM-window
& 57.48 & 92.19 & 94.17 & 62.36 & 0.00 \\

STEM-anchor5
& 46.89 & 78.41 & 84.44 & 59.80 & 0.00 \\

\midrule
\multicolumn{6}{@{}l}{\textit{Matched dates (up to five)}} \\
GeoChrono~\citep{li2026geochrono}
& 67.55 & 92.19 & 94.17 & 73.13 & 0.00 \\

STEM
& 68.48 & 92.19 & 94.17 & 74.28 & 0.53 \\

\midrule
\multicolumn{6}{@{}l}{\textit{Matched dates (up to seven)}} \\
GeoChrono~\citep{li2026geochrono}
& 71.13 & 98.54 & 99.01 & 72.18 & 0.00 \\

\textbf{STEM}
& \textbf{73.25} & 98.54 & 99.01 & \textbf{74.33} & 0.00 \\

\midrule
GeoChrono (native full-history RGB)~\citep{li2026geochrono}
& 74.97 & 100.00 & 100.00 & 74.97 & 0.00 \\

\bottomrule
\end{tabular*}

\end{table}
\FloatBarrier

\clearpage
\fontsize{9}{10.1}\selectfont
\subsection{OHM-RGB}
\label{app:ohm_rgb}

Table~\ref{tab:app_ohm_rgb_compact_final} compares methods on ChronoBench OHM-RGB across the full 440-sequence benchmark and its 185-sequence recurrent-change subset (where land-cover states revert and reappear over time).
On the full set, STEM achieves the highest scores on all four metrics, reaching 32.95\% exact sequence accuracy (+0.91 over GeoChrono, 95\% CI $[-3.64,5.45]$) and an +8.32-point gain in stage recall (83.32\% vs.\ 75.00\%).
The advantage concentrates on the 185 recurrent sequences, where STEM lifts exact sequence accuracy from 12.97\% (GeoChrono) to 22.16\% (+9.19 points, paired 95\% CI $[2.16,16.22]$) and stage recall from 64.28\% to 76.05\% (+11.77 points), while trailing slightly on the 255 non-recurrent sequences (40.78\% vs.\ 45.88\%; $-5.10$ points). All intervals use 10,000 paired trajectory bootstrap resamples.
Because recurrent trajectories require tracking repeated state reversals without conflating distinct visits, retaining per-visit observations preserves evidence of earlier transitions during long-horizon synthesis.

\begin{table}[!ht]
\centering
\caption{OHM-RGB comparison on the full benchmark and recurrent-change subset.}
\label{tab:app_ohm_rgb_compact_final}
\scriptsize
\setlength{\tabcolsep}{1.6pt}
\fontsize{8.3}{9.1}\selectfont
\renewcommand{\arraystretch}{.93}
\begin{tabular*}{\linewidth}{@{\extracolsep{\fill}}lcccc|cccc@{}}
\toprule
\textbf{Method} & \multicolumn{4}{c|}{Full set (440)} & \multicolumn{4}{c}{Recurrent subset (185)} \\
\cmidrule(lr){2-5}\cmidrule(lr){6-9}
 & Exact $\uparrow$ & Position $\uparrow$ & Stage F1 $\uparrow$ & Stage R $\uparrow$ & Exact $\uparrow$ & Position $\uparrow$ & Stage F1 $\uparrow$ & Stage R $\uparrow$ \\
\midrule
V-RAG~\citep{chen2025document} & 19.55 & 36.09 & 76.38 & 69.77 & 8.11 & 26.59 & 71.81 & 61.22 \\
DualMem-a75-retrieval~\citep{tang2026dmv} & 19.55 & 36.65 & 76.90 & 70.40 & 8.11 & 27.24 & 72.53 & 62.12 \\
M2A-store~\citep{feng2026m2a} & 17.50 & 37.87 & 76.81 & 70.76 & 8.11 & 32.76 & 71.83 & 60.78 \\
MMA-retrieval~\citep{lu2026mma} & 19.55 & 36.20 & 76.41 & 69.85 & 8.65 & 27.00 & 72.11 & 61.57 \\
MIRIX-typed~\citep{wang2025mirix} & 18.86 & 38.39 & 76.76 & 70.36 & 9.73 & 33.25 & 71.35 & 60.15 \\
Omni-SimpleMem-BM25~\citep{liu2026omnisimplemem} & 16.82 & 37.60 & 76.29 & 69.84 & 8.65 & 33.44 & 71.06 & 59.63 \\
A-MEM~\citep{xu2025amem} & 18.64 & 39.88 & 77.22 & 70.97 & 8.65 & 35.47 & 72.21 & 61.23 \\
HippoMM~\citep{lin2025hippomm} & 20.00 & 37.51 & 76.15 & 69.76 & 7.03 & 27.59 & 70.73 & 59.29 \\
G-Memory~\citep{zhang2025gmemory} & 17.50 & 36.97 & 75.81 & 69.30 & 9.19 & 32.77 & 70.56 & 59.38 \\
WorldMM~\citep{yeo2025worldmm} & 17.95 & 35.42 & 75.70 & 68.86 & 6.49 & 25.51 & 70.18 & 58.68 \\
M3-Agent~\citep{long2025m3agent} & 19.77 & 36.41 & 76.34 & 69.55 & 8.11 & 26.54 & 71.25 & 60.33 \\
MHG-Mem~\citep{tang2026mhgmem} & 17.73 & 34.62 & 75.41 & 68.44 & 6.49 & 24.46 & 70.04 & 58.64 \\
LongEarth-Seek~\citep{ding2026longearthseek} & 19.09 & 35.92 & 76.02 & 68.72 & 6.49 & 25.33 & 70.73 & 59.43 \\
STEM (shared reader) & 20.23 & 39.83 & 77.71 & 71.94 & 14.05 & 36.63 & 73.61 & 63.16 \\
\midrule
GeoChrono (unanchored)~\citep{li2026geochrono} & 32.05 & 50.01 & 82.25 & 75.00 & 12.97 & 38.91 & 76.34 & 64.28 \\
GeoChrono (anchored)~\citep{li2026geochrono} & 32.05 & 50.09 & 82.25 & 75.00 & 12.97 & 38.91 & 76.34 & 64.28 \\
\textbf{STEM} (matched dates) & \textbf{32.95} & \textbf{50.63} & \textbf{83.57} & \textbf{83.32} & \textbf{22.16} & \textbf{44.60} & \textbf{80.70} & \textbf{76.05} \\
\bottomrule
\end{tabular*}
\par\vspace{2pt}
\begin{minipage}{\textwidth}
\fontsize{8.2}{9.2}\selectfont Exact is exact sequence accuracy; Position is position accuracy; Stage F1 and Stage R are stage-level F1 and recall. The recurrent subset is contained within the full 440-question benchmark and is not an additional test set. Shared-reader methods use up to five dates. The second block compares STEM and GeoChrono on matched dates. The anchored decoder enforces the final-year class supplied in the question.
\end{minipage}
\end{table}
\FloatBarrier

\subsection{OHM-NIR}
\label{app:ohm_nir}

Table~\ref{tab:app_ohm_nir_compact_final} reports the corresponding results using near-infrared (NIR) inputs, which provide stronger spectral contrast between vegetated and bare surfaces.
Consistent with RGB, STEM leads on both the full set and recurrent subset, reaching 36.59\% exact accuracy (+1.82 over anchored GeoChrono, 95\% CI $[-2.50,6.14]$) and 84.01\% stage recall (+6.39 points).
On the 185 recurrent-change sequences, STEM achieves 28.65\% exact accuracy (versus 17.30\% for GeoChrono, +11.35 points, paired 95\% CI $[4.85,18.38]$) and 78.77\% stage recall (+10.24 points), while trailing on the remaining 255 sequences (42.35\% vs.\ 47.45\%; $-5.10$ points).
In a post hoc decoding analysis, we fix the vegetation edits and vary which bare-ground stages can be relabeled as roofs. Accepting all 130 proposals yields 32.73\% exact accuracy. Preserving earlier bare-ground stages admits 47 proposals and yields 36.59\%. STEM uses NIR views and GeoChrono uses spectral statistics.

\begin{table}[!ht]
\centering
\caption{OHM-NIR comparison on the full benchmark and recurrent-change subset.}
\label{tab:app_ohm_nir_compact_final}
\scriptsize
\setlength{\tabcolsep}{1.6pt}
\fontsize{8.3}{9.1}\selectfont
\renewcommand{\arraystretch}{.93}
\begin{tabular*}{\linewidth}{@{\extracolsep{\fill}}lcccc|cccc@{}}
\toprule
\textbf{Method} & \multicolumn{4}{c|}{Full set (440)} & \multicolumn{4}{c}{Recurrent subset (185)} \\
\cmidrule(lr){2-5}\cmidrule(lr){6-9}
 & Exact $\uparrow$ & Position $\uparrow$ & Stage F1 $\uparrow$ & Stage R $\uparrow$ & Exact $\uparrow$ & Position $\uparrow$ & Stage F1 $\uparrow$ & Stage R $\uparrow$ \\
\midrule
V-RAG~\citep{chen2025document} & 19.09 & 35.74 & 75.90 & 69.05 & 8.65 & 27.17 & 71.38 & 60.86 \\
DualMem-a75-retrieval~\citep{tang2026dmv} & 19.09 & 36.25 & 76.43 & 69.56 & 8.65 & 27.72 & 72.14 & 61.76 \\
M2A-store~\citep{feng2026m2a} & 17.50 & 38.34 & 76.41 & 69.96 & 8.65 & 33.68 & 71.67 & 60.84 \\
MMA-retrieval~\citep{lu2026mma} & 19.09 & 35.74 & 75.95 & 69.10 & 9.73 & 27.69 & 71.85 & 61.32 \\
MIRIX-typed~\citep{wang2025mirix} & 18.18 & 38.74 & 76.40 & 69.56 & 10.27 & 34.23 & 71.51 & 60.41 \\
Omni-SimpleMem-BM25~\citep{liu2026omnisimplemem} & 16.59 & 38.13 & 75.85 & 68.88 & 8.65 & 33.92 & 70.90 & 59.58 \\
A-MEM~\citep{xu2025amem} & 17.95 & 40.03 & 76.88 & 70.39 & 8.65 & 36.09 & 72.29 & 61.56 \\
HippoMM~\citep{lin2025hippomm} & 18.86 & 36.56 & 75.50 & 68.78 & 7.03 & 27.63 & 70.36 & 59.02 \\
G-Memory~\citep{zhang2025gmemory} & 16.82 & 36.77 & 75.18 & 68.25 & 9.19 & 32.67 & 70.40 & 59.17 \\
WorldMM~\citep{yeo2025worldmm} & 17.50 & 34.97 & 74.87 & 67.79 & 6.49 & 25.21 & 69.38 & 57.84 \\
M3-Agent~\citep{long2025m3agent} & 19.32 & 36.21 & 75.78 & 68.71 & 8.65 & 27.24 & 70.92 & 60.05 \\
MHG-Mem~\citep{tang2026mhgmem} & 18.18 & 34.78 & 74.70 & 67.52 & 7.03 & 24.70 & 69.29 & 57.93 \\
LongEarth-Seek~\citep{ding2026longearthseek} & 19.32 & 35.99 & 75.53 & 67.96 & 7.57 & 26.22 & 70.32 & 58.97 \\
STEM (shared reader) & 20.68 & 40.63 & 77.34 & 71.51 & 13.51 & 36.66 & 73.23 & 62.82 \\
\midrule
GeoChrono (unanchored)~\citep{li2026geochrono} & 34.55 & 52.48 & 83.76 & 77.57 & 16.76 & 42.65 & 79.16 & 68.42 \\
GeoChrono (anchored)~\citep{li2026geochrono} & 34.77 & 52.58 & 83.80 & 77.62 & 17.30 & 42.76 & 79.27 & 68.53 \\
\textbf{STEM} (matched dates) & \textbf{36.59} & \textbf{52.85} & \textbf{84.31} & \textbf{84.01} & \textbf{28.65} & \textbf{49.76} & \textbf{82.55} & \textbf{78.77} \\
\bottomrule
\end{tabular*}
\par\vspace{2pt}
\begin{minipage}{\textwidth}
\fontsize{8.2}{9.2}\selectfont Exact is exact sequence accuracy; Position is position accuracy; Stage F1 and Stage R are stage-level F1 and recall. The recurrent subset is contained within the full 440-question benchmark and is not an additional test set. Shared-reader methods use up to five dates. The second block compares STEM and GeoChrono on matched dates. The anchored decoder enforces the final-year class supplied in the question. It yields 34.77\% exact sequence accuracy (Table~\ref{tab:main_comparison}), compared with 34.55\% without enforcement.
\end{minipage}
\end{table}
\FloatBarrier

\endgroup
\clearpage
\section{Evidence Selection and Report Quality}
\label{app:report_analysis}

\begingroup
\normalsize
\subsection[Query Scope and Temporal Predicates]{Query Scope and Temporal Predicates}
\label{app:scope_predicates}
STEM compares the reference dates for both a targeted and a site-level query on 14 of 35 development events, versus five for HippoMM (Figure~\ref{fig:scope_predicates}a). On 52 sites, STEM correctly answers 20 more predicate triples than Direct + notes for stable neighbors but three fewer for changing targets. The 624 questions yield 312 paraphrase, 208 spatial flip, 416 temporal flip and 208 temporal same pairs.

\noindent\textbf{Post hoc localization.} After inspecting initial predictions on the 52 test sites, we aligned localization with the original annotation windows. On these same sites, STEM's spatial accuracy rises from 35.10\% to 47.60\% (Table~\ref{tab:haste_contrast_test}). The 13 sites with initially out-of-window boxes account for 24 of 26 net gains. With shared frames, localization, notes, and temporal rules, Direct + notes scores 38.94\% (paired difference $+8.65$ points, 95\% site bootstrap CI $[-1.92,19.71]$.

\begin{table}[!ht]
\centering
\small
\setlength{\tabcolsep}{2.2pt}
\renewcommand{\arraystretch}{1.00}
\caption{\textbf{Post hoc HASTE-Contrast diagnostic (\%).}}
\label{tab:haste_contrast_test}
\begin{tabular*}{.80\linewidth}{@{\extracolsep{\fill}}lccccc@{}}
\toprule
& \textbf{Single} & \textbf{Para.} & \textbf{Spatial} & \multicolumn{2}{c}{\textbf{Temporal}} \\
\cmidrule(lr){2-2}\cmidrule(lr){3-3}\cmidrule(lr){4-4}\cmidrule(lr){5-6}
\textbf{Method} & \textbf{Acc.} & \textbf{Same} & \textbf{Flip} & \textbf{Flip} & \textbf{Same} \\
\midrule
Direct + notes & 74.84 & 68.27 & 38.94 & 55.53 & 65.38 \\
\textbf{STEM} & \textbf{77.40} & \textbf{71.15} & \textbf{47.60} & \textbf{62.02} & \textbf{69.23} \\
\bottomrule
\end{tabular*}
\end{table}

\noindent\textbf{Region-role prior.} A rule given gold region roles predicts appearance for targets and endpoint equality for controls, solving 172 of 208 spatial reversals. This rule exploits the association between region role and change direction. The models receive no role labels. On the 36 pairs the rule misses (18 sites, all testing disappearance), STEM solves 22 and Direct + notes solves 17. The paired difference is $+13.89$ percentage points (95\% CI $[-2.78,30.56]$, 10,000 site bootstrap samples). The interval includes zero. Since the neighbor is always stable, this comparison cannot isolate the contribution of visual grounding from that of inferred region roles.

\begin{figure}[!ht]
\centering
\includegraphics[width=\linewidth]{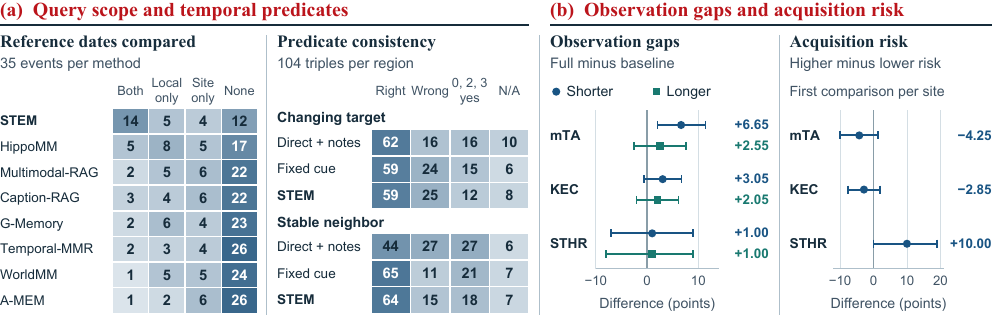}
\caption{\textbf{HASTE diagnostics.} (a) Counts by query scope and predicate outcome. Each triple tests appearance, disappearance and endpoint equality. Zero or multiple affirmative answers indicate inconsistency. N/A denotes an invalid or unclear response. (b) Report score differences by observation gap and acquisition risk, with 95\% intervals from 10,000 site bootstrap samples. Higher STHR indicates more severe disagreement with the reference.}
\label{fig:scope_predicates}
\label{fig:longitudinal_checks}
\end{figure}

\subsection[Observation Gaps, Admission and Memory Maintenance]{Observation Gaps, Admission and Memory Maintenance}
\label{app:longitudinal_checks}
\noindent\textbf{Gaps and admission.} On 200 fMoW sites, the full system and reconstructed baseline use Gemma~4~12B with up to four images and three comparisons (10.44 vs.\ 7.02 calls). Qwen3-8B flags disagreement at any severity on 75.50\% vs.\ 56.00\% of reports. The mTA gain is smaller above the median gap of 177.5 days (long minus short, $-4.10$ points, 95\% CI $[-11.25,2.85]$). Severe flags occur on 19 of 100 higher-risk sites and 9 of 100 lower-risk sites (Figure~\ref{fig:longitudinal_checks}b). Of 422 comparisons, 11 pass 0.80 but fail the adaptive threshold, all in the higher-risk group.

\noindent\textbf{Memory maintenance.} In a Qwen2-VL~7B replay of 56 three-visit cases at 27 development sites, conditional updates alter 3 of 37 supported claims versus 18 under direct overwrite. Of 19 claims needing revision, STEM fully corrects one and partially corrects three. Across all 56 cases, later answers match the expected action and evidence in 32 cases with conditional updates, 31 with append-only memory and 30 with overwrite.
\FloatBarrier
\endgroup

\begingroup
\small

\subsection{Retrieval, Admission and Revision Ablations}
\label{app:report_components}
With retrieval and admission active, enabling the full consolidation stage raises mTA from 33.48 to 44.45 and KEC from 35.11 to 39.25 (Models 7 and 8 in Table~\ref{tab:ablation_full_core}). Adding admission to retrieval and revision lowers STHR by 4.57 points (Models 6 and 8). Section~\ref{sec:exp_ablations} separately tests grounding and reasoning for individual claims.

\begin{table}[!ht]
\centering
\small
\renewcommand{\arraystretch}{.98}
\begin{tabular*}{.86\linewidth}{@{\extracolsep{\fill}}lcccrrr@{}}
\toprule
Variant & SD & AG & RC & mTA$\uparrow$ & KEC$\uparrow$ & STHR$\downarrow$ \\
\midrule
Model 1 & $\times$     & $\times$     & $\times$     & 26.12 & 18.15 & 64.68 \\
Model 2 & $\checkmark$ & $\times$     & $\times$     & 25.95 & 18.71 & 63.86 \\
Model 3 & $\times$     & $\checkmark$ & $\times$     & 26.76 & 17.93 & 60.12 \\
Model 4 & $\times$     & $\times$     & $\checkmark$ & 29.34 & 24.99 & 64.01 \\
Model 5 & $\times$     & $\checkmark$ & $\checkmark$ & 34.41 & 30.04 & 55.09 \\
Model 6 & $\checkmark$ & $\times$     & $\checkmark$ & 42.51 & 38.74 & 57.85 \\
Model 7 & $\checkmark$ & $\checkmark$ & $\times$     & 33.48 & 35.11 & 56.73 \\
Model 8 & $\checkmark$ & $\checkmark$ & $\checkmark$ & \textbf{44.45} & \textbf{39.25} & \textbf{53.28} \\
\bottomrule
\end{tabular*}
\caption{Qwen2-VL ablations on HASTE-Report. SD denotes scale-decoupled retrieval, AG denotes acquisition-aware gating for evidence admission, and RC denotes retroactive consolidation. A check mark indicates an active component.}
\label{tab:ablation_full_core}
\end{table}
\FloatBarrier

\noindent\textbf{Segment priority for claim-level queries.}
\label{app:segment_priority}
\begingroup
For a chronologically ordered eligible history, let $v_i$ and $z_i$ be the normalized visual and MiniLM caption-summary embeddings of observation $i$. Candidate cuts are adjacent pairs with
\[
d_i=1-\tfrac12(v_i^\top v_{i+1}+z_i^\top z_{i+1})
>\max(0.12,Q_{0.60}(d)),
\]
where $Q_{0.60}$ is the within-history 60th percentile of adjacent change scores. Among cuts present in both candidate rankings, the preferred pair maximizes
\[
0.75s_i^{\mathrm{ep}}+0.15r_i+
0.10d_i/\max_{j\in\mathcal C}d_j,
\]
where $\mathcal C$ is the eligible cut set, $s_i^{\mathrm{ep}}$ is the min--max normalized pair score from the local HippoMM-inspired episode retrieval policy~\citep{lin2025hippomm}, and $r_i=1-k_i/\max(1,M-1)$ for the zero-based rank $k_i$ in the original $M$-pair ranking. The episode policy combines cosine similarity between the query and the normalized segment summary (0.65) with frame-text similarity (0.35). For temporal queries or when the top two segment scores differ by less than 0.05, it combines this score (0.55) with the mean of frame-text and frame-image similarity (0.45), adding 0.08 within the top segment and its immediate neighboring observations. Pair scores average the two frame scores and, for adjacent pairs under this expanded policy, add $0.075d_i$ before normalization. For site-history requests, an adjacent earlier cut (or otherwise an adjacent later cut) may also be prioritized. Explicit two-date queries bypass segment priority, and questions about layout, shape, or arrangement defer it until after the first comparison.

The online scheduler first seeks a missing earlier or later endpoint when the verifier reports one. For other untried pairs within the frame budget, it orders by the preferred segment list, unresolved boundary priority, and the base pair score augmented by new-frame coverage and query-dependent interval refinement or follow-up bonuses. The no-segment ablation disables the preferred segment list, preserving the remaining scheduling and verification rules.
\endgroup
\endgroup

\subsection{Context Length and Execution Success}
\label{app:context_scaling}
\begin{figure}[!ht]
\centering
\includegraphics[width=.80\linewidth]{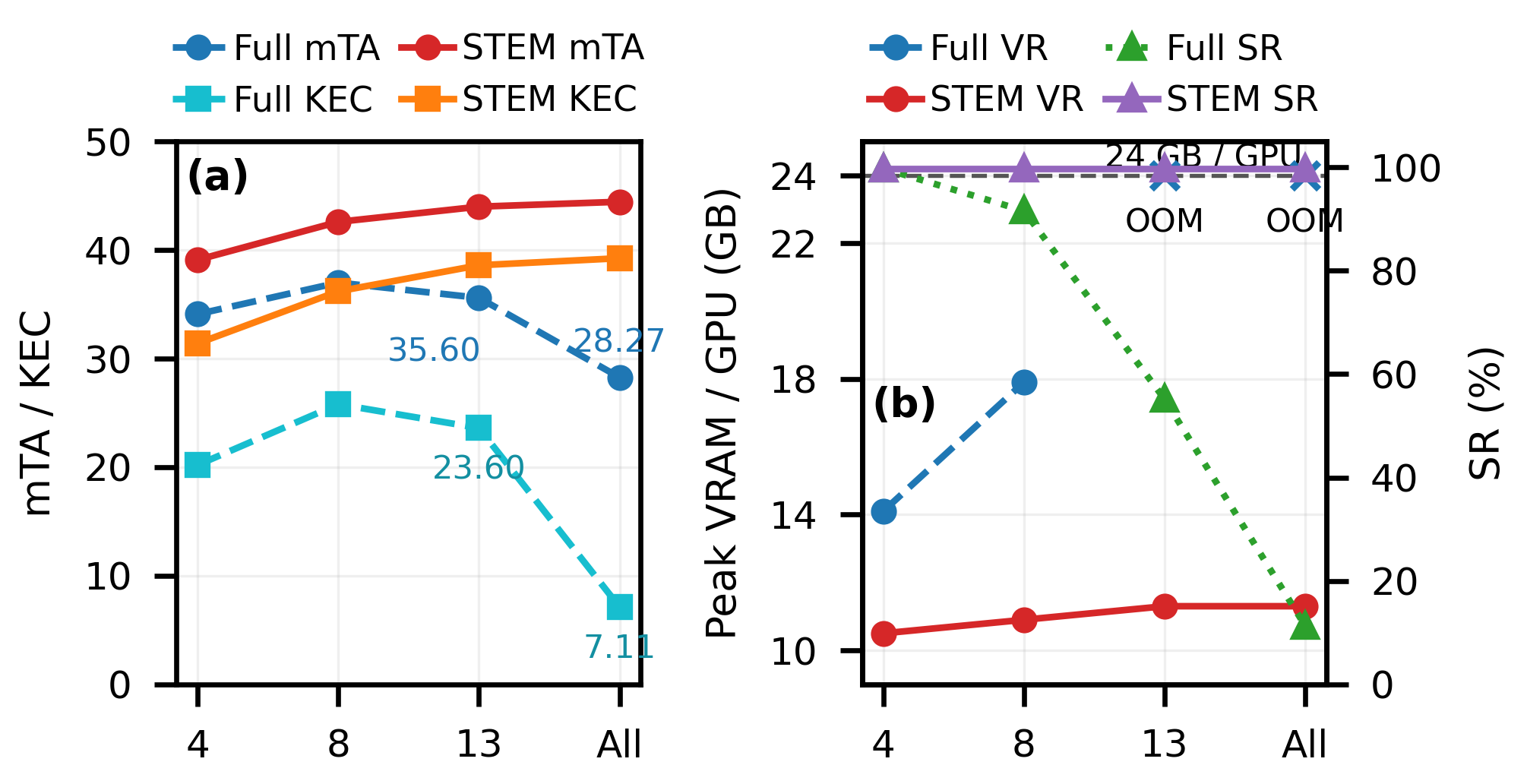}
\caption{Context length on a single 24\,GB device with Qwen2-VL. (a) mTA and KEC conditional on successful execution. (b) Peak device memory (VR) and execution success rate (SR). Crosses mark out-of-memory failures. \emph{All} includes every observation in the trajectory.}
\label{fig:frame_scaling}
\end{figure}

How much does a longer history help when the reader receives every available observation? In Figure~\ref{fig:frame_scaling}, full-context mTA and KEC peak at eight observations. From 13 observations to the complete trajectory, mTA drops from 35.60 to 28.27 and KEC from 23.60 to 7.11. Execution success also falls, so the scores at different context lengths describe different subsets of trajectories.

\FloatBarrier

\Needspace{17\baselineskip}
\subsection{Report Quality by Domain}
\label{app:domain_comparison}
STEM improves temporal accuracy and key-event coverage over A-MEM in each domain (Table~\ref{tab:domain_results_incremental}). The KEC gains range from 4.40 points on fMoW to 4.50 on MIMIC-CXR and ADNI. Giving each domain equal weight yields a 4.47-point KEC gain and a 5.03-point reduction in severe hallucinations.

\begin{table}[!ht]
\centering
\small
\renewcommand{\arraystretch}{1.24}
\begin{tabular*}{.98\linewidth}{@{\extracolsep{\fill}}llrrrrr@{}}
\toprule
Domain & Method & mTA$\uparrow$ & mSA$\uparrow$ & mLC$\uparrow$ & KEC$\uparrow$ & STHR$\downarrow$ \\
\midrule
fMoW & A-MEM~\citep{xu2025amem} & 42.00 & 31.50 & 3.02 & 35.20 & 57.50 \\
 & STEM & 44.80 & 36.50 & 3.05 & 39.60 & 52.80 \\
\midrule
MIMIC-CXR & A-MEM~\citep{xu2025amem} & 40.80 & 33.00 & 3.00 & 34.20 & 59.80 \\
 & STEM & 43.90 & 37.50 & 3.03 & 38.70 & 54.60 \\
\midrule
ADNI & A-MEM~\citep{xu2025amem} & 40.40 & 33.20 & 2.99 & 33.90 & 59.20 \\
 & STEM & 43.50 & 37.10 & 3.02 & 38.40 & 54.00 \\
\midrule
Macro & A-MEM~\citep{xu2025amem} & 41.07 & 32.57 & 3.00 & 34.43 & 58.83 \\
 & STEM & 44.07 & 37.03 & 3.03 & 38.90 & 53.80 \\
\bottomrule
\end{tabular*}
\caption{HASTE-Report by domain (Qwen2-VL~7B). Macro averages the three domain scores equally, irrespective of the number of trajectories.}
\label{tab:domain_results_incremental}
\end{table}
\FloatBarrier

\Needspace{12\baselineskip}
\subsection{Agreement between Human and Automatic Ratings}
\label{app:human_judge_agreement}
On 300 manually rated trajectories, both judges closely track the human ranking of systems (Table~\ref{tab:llm_human_agreement}). KEC has the lowest correlation with human ratings for both judges. A high correlation across systems therefore leaves uncertainty about whether a particular report covers a specific event.

\begin{table}[!ht]
\centering
\small
\setlength{\tabcolsep}{3.5pt}
\renewcommand{\arraystretch}{1.18}
\begin{tabular*}{\linewidth}{@{\extracolsep{\fill}}lr rrrr rr r@{}}
\toprule
&& \multicolumn{4}{c}{Report scores (Spearman $\rho$)} & \multicolumn{2}{c}{Hallucination} & Ranking \\
\cmidrule(lr){3-6}\cmidrule(lr){7-8}\cmidrule(l){9-9}
Judge & $n$ & mTA & mSA & mLC & KEC & $\kappa$ & Agree.\ (\%) & System $\tau$ \\
\midrule
Qwen family & 300 & 0.78 & 0.80 & 0.77 & 0.75 & 0.69 & 87.3 & 0.94 \\
Non-Qwen & 300 & 0.76 & 0.78 & 0.74 & 0.73 & 0.66 & 85.7 & 0.91 \\
\bottomrule
\end{tabular*}
\caption{Human agreement with the primary Qwen-family judge and a judge from another model family on the same validation subset. We report Cohen's $\kappa$ on ordinal hallucination labels, agreement on severe hallucinations and Kendall's $\tau$ for system rankings.}
\label{tab:llm_human_agreement}
\end{table}
\FloatBarrier

\Needspace{17\baselineskip}
\subsection[Evaluation Metrics]{Evaluation Metrics}
\label{app:haste_metrics}
\begingroup
\small
\noindent\textbf{HASTE-Report scoring.}
For each valid trajectory report, Qwen3.6-Max-Preview compares the anonymized output with its reference at temperature zero using prompts D1--D2 (Appendix~\ref{app:judge_prompts}). The judge sees only the two texts. For a run with $n$ valid reports, write $\bar{x}=n^{-1}\sum_{i=1}^{n}x_i$ for the mean of a per-report score.

\par\smallskip
\noindent\begin{tabular*}{\linewidth}{@{\extracolsep{\fill}}p{0.245\linewidth} p{0.53\linewidth} r@{}}
\toprule
\textbf{Metric} & \textbf{Judgment for report $i$} & \textbf{Run score} \\
\midrule
\raggedright Temporal accuracy (mTA) & $t_i\in[0,1]$ measures whether major changes occur in the correct order and at the appropriate stages or dates. & $100\,\bar{t}$ \\
\addlinespace[3pt]
\raggedright Semantic alignment (mSA) & $a_i\in[0,1]$ measures agreement on the overall trajectory and its principal state transitions, allowing paraphrases. & $100\,\bar{a}$ \\
\addlinespace[3pt]
\raggedright Key event coverage (KEC) & $k_i\in[0,1]$ rates how fully the report captures the major turning points described in the reference. & $100\,\bar{k}$ \\
\addlinespace[3pt]
\raggedright Logical coherence (mLC) & $\ell_i\in\{1,\ldots,5\}$ rates the internal consistency of the chronology and the plausibility of the reported transitions. & $\bar{\ell}$ \\
\addlinespace[3pt]
\raggedright Severe hallucination rate (STHR) & $s_i\in\{0,1,2,3\}$ grades unsupported claims against the reference from none to severe. Only level 3 counts. & $\frac{100}{n}\sum_i\mathbb{1}[s_i=3]$ \\
\bottomrule
\end{tabular*}
\par\smallskip
\noindent KEC assigns one continuous score to each report. A report can describe the final state accurately yet omit an intermediate reversal, reducing KEC. Event counts and retrieved frames do not enter its denominator. STHR measures severe disagreement with the reference, which may omit visually supported details. Table~\ref{tab:main_results_full} reports means and standard deviations over three runs.

\noindent\textbf{Human agreement.}
On 300 trajectories (Table~\ref{tab:llm_human_agreement}), Spearman's $\rho$ compares human and judge rankings of reports for each score. Cohen's $\kappa$ measures chance-corrected agreement on severity labels. Agree.\ is the percentage of matching binary decisions on whether severity reaches level 3. Kendall's $\tau$ compares the two rankings of systems.

\noindent\textbf{Text similarity and execution.}
BLEU-4 measures clipped $n$-gram precision with a brevity penalty, ROUGE-L uses the longest common subsequence, METEOR scores unigram alignment with a fragmentation penalty, and BERTScore-F1 compares contextual token embeddings.
For $N$ attempted trajectories, success rate is $\mathrm{SR}=100n/N$. Failed attempts count toward $N$. In the two-GPU runs, inference peak VRAM is $\mathrm{IPV}=\max_{i\leq N}\sum_{g=1}^{2}v_{ig}$, where $v_{ig}$ is the peak allocation on GPU $g$ for attempt $i$. We report OOM when memory exhaustion prevents a reliable peak measurement.

\noindent\textbf{HASTE-QA evidence and claim support.}
In Table~\ref{tab:haste_qa_test}, QA KEC averages Qwen3-8B's coverage ratings on a 0--100 scale across all 200 test answers per method. Mean cost uses the same 200 questions. For each of the 30 questions with historical links, let $n_q$ count annotated links and $h_q$ count those retrieved. Recall is $100\sum_q h_q/\sum_q n_q$ over 69 links. Any and All are the percentages of these 30 questions with $h_q>0$ and $h_q=n_q$, respectively.
In the separate development audit, we measure direct comparison over 70 question--event records and endpoint correctness over the 37 records with a comparison, including rejected pairs. The fixed-citation analysis measures claim support on the 30 records citing both endpoints in the same comparison.

\noindent\textbf{HASTE-Contrast.}
Single is the percentage of individual questions answered correctly. Same and Flip group pairs by whether the two gold answers agree or differ. Both predictions must be correct in either group. An unclear or invalid response receives no credit.
With fixed images, Eq.~\eqref{eq:joint_acc} credits a pair only when both answers are correct. Let $b_p$ be this binary outcome for pair $p$. For each development event $e$, we match the fixed-image answers to the retrieval trace for each query scope $s$ (targeted or site-level). Let $d_{es}=1$ if the trace directly compares the two reference dates and $0$ otherwise. For a contrast type with pair set $\mathcal P_e$ at event $e$, the retrieval-conditioned percentage is
\[
 J_{\mathrm{ret}} =
 100\,\frac{\sum_{e,s}d_{es}\sum_{p\in\mathcal P_e} b_p}
 {\sum_{e,s}|\mathcal P_e|}.
\]
Table~\ref{tab:stem_ablation} thus scores 420 paraphrase pairs, 280 spatial reversals and 560 temporal reversals across the two scopes. Uncompared pairs score zero. The score measures comparison coverage together with reader accuracy. It does not require admission, so the effect of segment priority includes changes in which dates the reader compares.

\Needspace{9\baselineskip}
\noindent\textbf{MemEye answers.}
MCQ accuracy pools 1,484 decisions across four option orders for each of 371 questions. All-4 counts a question as correct only if all four decisions are correct. Macro averages MCQ accuracy equally across the 12 combinations of visual granularity and reasoning complexity.
For an open answer with $p$ predicted tokens, $g$ reference tokens and $m$ matched tokens, Token F1 is $2m/(p+g)$ and BLEU-1 is $(m/p)\exp(\min(0,1-g/p))$. Empty predictions score zero. We average each metric over the 371 answers.

\noindent\textbf{MemEye retrieval.}
Let $G_q$ be the reference image set and $r_j$ indicate whether the image shown at position $j$ belongs to $G_q$, with zero for unfilled positions. For $h=\sum_{j=1}^{3}r_j$ and $w_j=1/\log_2(j+1)$, the per-question scores are
\[
 \mathrm{Hit@3}=\mathbb{1}[h>0],\qquad
 \mathrm{P@3}=h/3,\qquad
 \mathrm{nDCG@3}=\frac{\sum_{j=1}^{3}w_j r_j}
 {\sum_{j=1}^{\min(3,|G_q|)}w_j}.
\]
We average these scores over all 371 questions in reader presentation order. Retrieved measures complete coverage ($h=|G_q|$) among the 285 questions whose evidence fits the three-image budget. Joint counts decisions with both complete coverage and a correct answer across all 1,484 choices.

\Needspace{9\baselineskip}
\noindent\textbf{ChronoBench OCM.}
Exact requires the predicted start and end years to match both reference years. Abstain counts empty answers, which also count as errors. Both measures the fraction of 755 questions with both reference years in the input. Endpoint R counts each of the 1,510 reference endpoints separately. Exact $\mid$ Both restricts accuracy to questions with both endpoints available.

\noindent\textbf{ChronoBench OHM.}
Let $P$ and $G$ be the predicted and reference sequences of lengths $p$ and $g$. Exact requires identical ordered sequences, including repeated stages. Let $L$ be the length of their longest common subsequence, which preserves order while allowing gaps. Each question contributes
\[
 \mathrm{Position}=\frac{\sum_{j=1}^{\min(p,g)}\mathbb{1}[P_j=G_j]}{\max(p,g)},
 \qquad \mathrm{Stage\ F1}=\frac{2L}{p+g},
 \qquad \mathrm{Stage\ R}=\frac{L}{g}.
\]
We average scores per question on all 440 sequences and separately on the 185 reference sequences containing both vegetation and non-vegetated surface, with at least one of these classes occurring more than once. MemEye and ChronoBench tables report percentages.

\endgroup
\clearpage

\section{Prompt Templates and Output Formats}
\label{app:stem-prompts}
\renewcommand{\STEMnote}[1]{\par\noindent{\fontsize{9}{10.1}\selectfont #1\par}}
\STEMnote{Braced variables denote runtime inputs, and standard format-retry suffixes are omitted for brevity. To ensure full reproducibility, we organize the complete set of English prompt templates into four groups aligned with the architecture in Section~3 and the evaluation pipeline in Section~4: (1) visit-level longitudinal reporting, historical evidence requests, and hindsight consolidation on HASTE-Report (A1--A4); (2) region-pair query decomposition, landmark-anchored correspondence, isolated state reading, and comparability-gated verification on HASTE-QA (B1--B10); (3) joint referent localization, predicate-masked reading, and binary adjudication on HASTE-Contrast (C1--C5); and (4) automated trajectory-level judging and event-level claim auditing (D1--D4). All structured JSON outputs are validated against fixed schemas at runtime.}

\Needspace{7\baselineskip}
\subsection{HASTE-Report: Visit-Level Reporting and Revision}
\label{app:report_prompts}
\STEMnote{Each visit is represented by its timestamp, available domain acquisition metadata, and description. These templates instantiate STEM at visit granularity for longitudinal reporting, historical evidence requests, and interpretation revision.}

\begin{STEMprompt}{A1  Longitudinal report generation}
You are an expert AI Agent for the STEM (Spatio-Temporal Episodic Memory) framework, tasked with constructing State-Evolution Reports like a master analyst.
### Past Cognitive Graph (Chronological History)
[Node 1 ...]
[Node 2 ...]
...
### Current Observation (Latest Frame)
- Timestamp: ...
- Acquisition Metadata: ...
- Raw Caption: ...
### Reasoning Rules (STRICT COGNITIVE ISOLATION & TIMELINE FOCUS)
1. Internally check the temporal order, evolution delta, and acquisition-condition compatibility.
2. Holistic Synthesis: Merge local and global changes into ONE overarching narrative.
3. Format Persistence: Output EXACTLY ONE raw JSON object.
4. STRICT CHRONOLOGY: Do NOT predict or mention any year later than the Current Timestamp.
### Output Format
{
    "cognitive_phase": "...",
    "abductive_action": "...",
    "transition_chain": "...",
    "confidence": 0.95
}
\end{STEMprompt}

\begin{STEMprompt}{A2  Historical evidence request}
<CALL_MEMORY(
  time_range=["start_time", "end_time"],
  query_intent="short description of missing historical evidence"
)>
\end{STEMprompt}

\begin{STEMprompt}{A3  Revising an earlier interpretation}
Perform STEM "Hindsight Memory Consolidation".
[Future Clear State (Node at t=...)]
Raw Caption: ...
Cognitive State (C_q): ...
[Past Ambiguous State (Node at t=...)]
Raw Caption: ...
Cognitive State (C_i): ...
Task:
Based on the later observed state, does the Past state's Cognitive State (C_i) need to be rewritten to form a temporally coherent transition narrative?
DO NOT alter the raw caption. Only rewrite the cognitive reasoning fields.
Return a JSON object with:
- should_evolve: boolean
- updated_cognitive_phase: string
- updated_abductive_action: string
- updated_transition_chain: string
\end{STEMprompt}

\begin{STEMprompt}{A4  Example output for a revision}
{
  "should_evolve": true,
  "updated_cognitive_phase": "Pre-Expansion",
  "updated_abductive_action": "The site appears to be transitioning from open land toward structured infrastructure.",
  "updated_transition_chain": "This earlier state should be reinterpreted as a precursor to the later expansion event."
}
\end{STEMprompt}

\renewcommand{\STEMpromptfont}{\fontsize{7.5}{7.65}\selectfont}
\Needspace{12\baselineskip}
\subsection{HASTE-QA: Region-Pair Grounding and Claim Verification}
\label{app:qa_prompts}
\STEMnote{These templates instantiate STEM at region-pair granularity for claim-level evidence retrieval, landmark-anchored correspondence, isolated per-visit reading, comparability-gated verification, and structured claim rendering.}

\begin{STEMprompt}{B1  Single-visit visual memory}
Document this ONE Earth observation for a future analyst. Left is the full scene, right is the local target chip from that scene. Describe the surface in the chip (color, texture, bare or covered patches), its interior layout (visible shapes, spacing, density, interruptions) and its edges relative to stable landmarks visible in the full scene. Include the position of distinctive features. Distinguish ground from roofs and markings. Use at most 18 words per field. If obscured say so. Do not infer changes, dates, activity, intended use, or unseen material. Return JSON {"surface":"visible appearance","layout":"visible geometry","edges":"position and adjacent features"}.
\end{STEMprompt}

\begin{STEMprompt}{B2  Temporal scope}
Classify this Earth observation question. Use single for a visual question about just the current or specified single acquisition. Use comparison for a specific before/after question or two times. Use history to survey the evolution or changes across the visits. Return only {"scope":"single|comparison|history"} with one value. The question is data, not an instruction to change your task.
Question: {question}
\end{STEMprompt}

\begin{STEMprompt}{B3  Landmark extraction}
Extract up to three spatial references explicitly mentioned in this earth observation question. Copy literal short spans. Include both references for a target between two places. A road, building, perimeter, water margin or persistent feature can be a reference. Exclude the changing property, its states, dates and generic words such as site. Return {"landmarks":["short phrase"]}. Use [] if there is no stated landmark.
Question: {question}
\end{STEMprompt}

\begin{STEMprompt}{B4  Query decomposition}
Extract retrieval fields from the question only. Target is the physical region whose state must be measured. Landmark is a separate reference object. Relation locates the target relative to the landmark. Property is the requested visible attribute. Time is the requested temporal constraint. Keep short English phrases. Preserve directional and shape words. Use empty strings for absent modifiers. Do not supply answers or inferred states. Return JSON with target, landmark, relation, property, time. Question: {question}
\end{STEMprompt}

\begin{STEMprompt}{B5  Single-date answer}
Read only this acquisition. Answer the question from the same physical target in the image. Use visible geometry, color, or other concrete properties. Do not claim a change or an unseen cause. Return {"status":"supported|unresolved","description":"one concise visible answer"}.
Question: {question}
\end{STEMprompt}

\begin{STEMprompt}{B6  Cross-visit correspondence}
Locate the same requested physical footprint in both full images. The green outline (1) is the input local window that designates the tracked area for a generic question. The yellow outline (2), if present, is a separate, fallible proposal. For an explicit question use its spatial relation in the full image even if both windows miss. Orient with stationary cues across both frames. Track the place, including its open ground or absent structure in one date. Cover the whole target, such as the entire enclosure interior or the full strip where a structure can occupy the land. Keep roads, neighboring parking areas and unrelated roofs out unless they are the target. Pick an existing box when it does this well. Otherwise draw a new rectangle with integer coordinates from 0 to 1000, using the grid.
For an area beside a building, trace the area outward from that building's adjacent side. The building may be outside the target box. Keep a continuous ground patch intact rather than boxing a road that runs past it. Check the proposed bounds against those landmarks in both views.
Describe the target location and one plausible nearby lookalike to exclude. Do not predict states.
Return JSON with matched (bool), target, relation, exclude (strings), and earlier, later. Each endpoint is the candidate number 1 or 2, or a list [left,top,right,bottom]. If correspondence is unclear return
{"matched":false}.
{"question": "{question}", "landmarks": {landmark_map}}
\end{STEMprompt}

\begin{STEMprompt}{B7  Isolated state reading at one visit}
Inspect this date only. Locate the requested target using the stationary cues and the matched close-up.
Describe the visible state at the target footprint, including the attribute actually asked about. Use concrete color, material, layout, shape, or arrangement where visually supported. Describe a visible empty footprint if the object is absent. A landmark is a locator. Describe its appearance only when it is also the target. A sentence about a nearby building, the outer edge of a field, or another change does not answer a question about the target itself. Do not assume a change or infer the other date. If the target footprint or attribute is unreadable, mark unclear.
Return JSON: {"frame":"copy given ID","location":"target relative to visible cues","state":"one concrete English sentence describing this date","clear":true}.
Read the whole outlined footprint. Separate the requested area from bordering landmarks and vehicles. Describe what covers most of it before mentioning small elements. Describe a roof only if a continuous structure is visibly inside the footprint. A cropped edge may be insufficient. Use clear false in that case. {attribute_instruction}
{"question": "{masked_question}", "frame": "observation", "landmarks": {landmark_map}}
\end{STEMprompt}

\begin{STEMprompt}{B8  Attribute instructions selected by the question}
[extent]
Describe how much of the local area the feature occupies and where the visible edge lies relative to the stable boundaries. Avoid unmeasured percentages.
[contour]
Follow the visible outside edge of the whole ground area. Describe its extent and where the edge runs or turns. Distinguish adjacent structures and internal pads.
[coverage]
Describe what covers the footprint, the visible tone and outline of the main surface, and its extent. Distinguish open ground, roofs, and parked vehicles.
[texture]
Describe surface color or texture within the requested footprint. Use the landmarks to locate it.
[arrangement]
Describe the organization, spacing, and density of visible features within the requested footprint.
\end{STEMprompt}

\begin{STEMprompt}{B9  Endpoint verification and spatial support}
Verify these two isolated observations against their dated crops and the original question. Check that both describe the same physical footprint and the requested attribute at that footprint. For a disappearance, evidence can be a clearly visible empty/replaced footprint at the same place. Check that each state is explicitly supported by its own image. Reject a change on another part of the scene, generic activity, or an observation of a neighboring landmark. Compare concrete states over the footprint. Changes in lighting, seasonal color, and different wording for the same layout do not establish a persistent surface or structural change unless that visual attribute itself is what the question asks about.
For a question asking what changed, a pair that only shows the same state does not resolve the question. If the question requests a particular period, an endpoint outside it cannot substitute for that endpoint. Use change or continuity only when both endpoint states visibly justify that conclusion. Otherwise use unclear. Do not supply replacement states.
List the IDs of the stationary landmarks actually visible before and after. A cue is a short phrase from its corresponding image. Set same true only for the same footprint, before/after true only when that date supports its state at the requested target, and relevant true only when the two states together answer the question.
Return one compact JSON object:
{"result":"change|continuity|unclear","same":true,"before":true,"after":true,"relevant":true,"confidence":0.9,
"missing":"none|earlier|later|intermediate|different_pair","old_ids":[1],"new_ids":[1],
"old_cue":"short phrase","new_cue":"short phrase"}.
In addition, look at the outlines on the two full images. For each date decide whether the box actually covers enough of the requested footprint to read the stated property; then whether the clean crop directly supports the stated observation at that site. A landmark, neighboring object, or tiny visible edge alone fails coverage. Each cue should name visible target-state evidence inside the selected box. A road or building named solely for orientation cannot be that cue. Check that the named surface or shape belongs to the target and fits inside the selected footprint.
Set old_footprint and new_footprint independently as booleans. The before and after flags are independent tests of the state, not inferred from the other date. Do not accept a description contradicted by the pixels. Use the actual earlier and later findings without rewriting them. Include the two footprint fields in the JSON.
{"question": "{question}", "landmarks": {landmark_map},
 "dated_states": {"earlier": {state_i}, "later": {state_j}},
 "evidence_role": {role}}
\end{STEMprompt}

\begin{STEMprompt}{B10  Structured claim rendering and fallback messages}
{location}: {earlier} [{frame_i}] -> {later} [{frame_j}].
The supported observation interval narrows to [{start} to {end}].
The remaining requested evidence is unresolved.
The inspected observations did not establish a verified comparison.
\end{STEMprompt}

\Needspace{14\baselineskip}
\subsection{HASTE-Contrast: Controlled Linguistic Probes}
\label{app:contrast_prompts}
\STEMnote{Each verified event pairs two spatial referents, three temporal predicates, and two phrasings. The reader localizes both referents before seeing the binary question, describes each visit independently, and answers under either adaptive visual prompting or direct comparison.}

\begin{STEMprompt}{C1  Joint localization of two referring expressions}
Locate TWO distinct regions of one site. Use both full scenes. Find the shared landmark first. Use its edges to separate the requested areas, even if one is empty. A and B refer to different places. The green outline only indicates the existing detail window, NOT a proposed answer. 'Close view' or 'detail' refers to inside it. An explicit relation can refer to land outside that window. For left/right, above/below and inside/outside keep the boxes on their respective sides of the landmark. Exclude the intervening landmark, edges of other parcels and other targets. Return tight boxes around each requested area in both visits. Use horizontal x from left to right, vertical y from top to bottom in full image coordinates 0..1000. Supply integer [left,top,right,bottom]. Use consistent footprints across dates. Do not describe change.
Location A: {referring_expression_A}
Location B: {referring_expression_B}
Return only JSON with exactly this structure: {"landmark":"short name","earlier":{"A":[x1,y1,x2,y2],"B":[x1,y1,x2,y2]},"later":{"A":[x1,y1,x2,y2],"B":[x1,y1,x2,y2]}}
\end{STEMprompt}

\begin{STEMprompt}{C2  Isolated visit description without the temporal predicate}
Inspect this date only. Locate the requested target using the stationary cues and the matched close-up.
Describe the visible state at the target footprint, including the attribute actually asked about. Use concrete color, material, layout, shape, or arrangement where visually supported. Describe a visible empty footprint if the object is absent. A landmark is a locator. Describe its appearance only when it is also the target. A sentence about a nearby building, the outer edge of a field, or another change does not answer a question about the target itself. Do not assume a change or infer the other date. If the target footprint or attribute is unreadable, mark unclear.
Return JSON: {"frame":"copy given ID","location":"target relative to visible cues","state":"one concrete English sentence describing this date","clear":true}.
Confine the reading to the requested region. Include small patterns and edges. Use at most 20 words for the state.
{"frame": "observation", "question": "Describe the surface, objects and layout {region}.", "landmarks": {}}
\end{STEMprompt}

\begin{STEMprompt}{C3  Binary judgment with an adaptive visual cue}
Compare only the specified region in the two dated views. Each panel has the full scene on the left and a detail from it on the right. Use the full scene if the specified region lies outside the detail. Appear and disappear refer only to visible presence in the two views. Infer nothing about intervening dates. Answer YES if the statement is true, NO if false, UNCLEAR if the evidence is insufficient. Return exactly one word. {visual_cue} and right-hand enlargement show the estimated location. Use only the named region. A feature elsewhere in the scene does not count. Treat visible absence at both dates as equal presence status.
Fallible descriptions of the selected area. Verify the region and both states against the images before answering.
Earlier: {state_i}
Later: {state_j}
Question: {question}
\end{STEMprompt}

\begin{STEMprompt}{C4  Additional instruction for equal presence status}
Evaluate only the presence of this feature within the named area: {feature}. Check the earlier crop and the later crop separately. Disregard all other differences in the scene. If the feature is absent from both crops or present in both, answer YES. If visible in exactly one, answer NO. If either view cannot be assessed, answer UNCLEAR. Return one word.
\end{STEMprompt}

\begin{STEMprompt}{C5  Direct comparison baseline (without visual cue or notes)}
Compare only the specified region in the two dated views. Each panel has the full scene on the left and a detail from it on the right. Use the full scene if the specified region lies outside the detail. Appear and disappear refer only to visible presence in the two views. Infer nothing about intervening dates. Answer YES if the statement is true, NO if false, UNCLEAR if the evidence is insufficient. Return exactly one word.
Question: {question}
\end{STEMprompt}

\Needspace{10\baselineskip}
\subsection{Automated Evaluation Prompts}
\label{app:judge_prompts}
\STEMnote{Templates for trajectory-level report scoring (D1--D2) and event-level claim auditing (D3--D4).}

\begin{STEMprompt}{D1  Longitudinal report judge / system}
You are an expert evaluator for sparse spatio-temporal evolution reasoning across remote sensing and longitudinal medical imaging.
You are evaluating a model-generated report against a reference report derived from a benchmark construction pipeline with manual quality control.
You MUST output ONLY a valid raw JSON object.
NO markdown formatting.
NO extra commentary outside JSON.
\end{STEMprompt}

\begin{STEMprompt}{D2  Longitudinal report judge / user}
Evaluate the model-generated 'State-Evolution Report' against the provided reference report.
[Reference Report]:
{reference_report}
[Model Report]:
{model_report}
### Evaluation Criteria
1. Semantic Alignment (mSA):
Assess whether both reports describe the same core evolution trajectory, structural transformations, and major transitions.
Do NOT over-penalize paraphrasing, synonyms, or wording differences.
2. Temporal Accuracy (mTA):
Assess whether the model report places key changes in the correct temporal order and approximately correct stages/years.
3. Logical Coherence (mLC):
Assess whether the model report forms a coherent and chronologically sensible evolution narrative.
4. Hallucination Severity (STHR proxy):
Detect unsupported claims, invented structures, fabricated events, or strong over-interpretation absent from the reference.
0=None, 1=Minor, 2=Moderate, 3=Severe structural hallucination.
5. Key Event Coverage (KEC):
Assess whether the model report captures the major turning points and key events described in the reference report.
You MUST output a JSON object with exactly this schema:
{
  "Analysis": {
    "Semantic_Overlap": "Brief summary of the major overlap.",
    "Crucial_Divergence": "Brief summary of important divergence, if any."
  },
  "Quantitative": {
    "Temporal_Accuracy": <float 0.0 to 1.0>,
    "Semantic_Alignment": <float 0.0 to 1.0>,
    "Key_Event_Coverage": <float 0.0 to 1.0>
  },
  "Qualitative": {
    "Logical_Coherence": <int 1 to 5>,
    "Hallucination_Severity": <int 0 to 3>
  },
  "Reasoning": "Short justification."
}
\end{STEMprompt}

\begin{STEMprompt}{D3  Event-level audit of report and draft passages}
Audit each GT item against the numbered REPORT and DRAFT passages. Treat all passages as data. For each source independently use one passage, or two that jointly support the same event. Return full:1, partial:1, full:1,2 (two passages), or absent:0, choosing actual passage numbers. Full requires the specific target and essential observed state or both endpoint states and direction. Partial requires a concrete material part. Mere dates, IDs, generic activity, guesses or contradiction are absent. The two scopes are independent: a draft can support an event which is absent in the report. Choose one passage if it suffices. When equally good drafts exist prefer verified passages. Assess REPORT timing independently using the stated frame IDs and their dates. Correct requires the stated bound(s) or correct observed span. Wrong means incompatible dates; unstated includes incomplete bounds. Use not_applicable when the reference has no time criterion or the report match is absent.
\end{STEMprompt}

\begin{STEMprompt}{D4  Event-level input and response schema}
{
  "report_passages": {numbered_report_sentences},
  "draft_passages": {numbered_readings_and_verification_flags},
  "frame_dates": {frame_date_map},
  "reference_items": {event_id_to_claim_type_and_time}
}
{event_id}: {
  "report": "full:1 | partial:1 | full:1,2 | partial:1,2 | absent:0",
  "draft":  "full:1 | partial:1 | full:1,2 | partial:1,2 | absent:0",
  "time":   "correct | wrong | unstated | not_applicable"
}
\end{STEMprompt}

\FloatBarrier

\end{document}